\documentclass[10pt,twocolumn,letterpaper]{article}
\usepackage[pagenumbers]{cvpr}   
\usepackage{graphicx}
\usepackage{amsmath}
\usepackage{amssymb}
\usepackage{booktabs}
\usepackage{multirow}
\usepackage{xcolor}
\usepackage{adjustbox}

\definecolor{todocol}{RGB}{200,30,90}

\newcommand{\fmr}[1]{FMR=$10^{-#1}$}
\newcommand{\vw}{\mathbf{w}}
\newcommand{\vz}{\mathbf{z}}
\newcommand{\Lcls}{\mathcal{L}_{\mathrm{cls}}}
\newcommand{\Lgap}{\mathcal{L}_{\mathrm{gap}}}

\newcommand{\papertitle}{A two-level quantile-gap loss on sample pairs: training face recognition
  with one photo per identity}

\usepackage{algorithm}
\usepackage{algpseudocode}
\usepackage{tikz}
\usetikzlibrary{positioning,arrows.meta,calc,fit,backgrounds,decorations.pathreplacing}
\renewcommand{\algorithmicrequire}{\textbf{Input:}}
\renewcommand{\algorithmicensure}{\textbf{Output:}}
\newcommand{\crefsetup}{%
  \crefname{section}{Sec.}{Secs.}\Crefname{section}{Section}{Sections}%
  \crefname{appendix}{Appendix}{Appendices}\Crefname{appendix}{Appendix}{Appendices}%
  \crefname{table}{Table}{Tables}\crefname{figure}{Fig.}{Figs.}%
  \crefname{equation}{Eq.}{Eqs.}\crefname{algorithm}{Algorithm}{Algorithms}}
\newif\ifcompact
\newif\ifjournal
\newcommand{\paperbody}{%
  \section{Introduction}
\label{sec:intro}

\newcommand{\motivfig}{\centering
\ifdim\linewidth<4in\def\motivw{\linewidth}\else\def\motivw{0.55\linewidth}\fi
\includegraphics[width=\motivw]{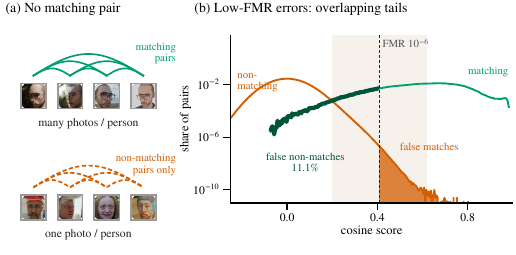}
\caption{Motivation. (a)~A single-photo corpus contains no matching pair (synthetic faces). (b)~Scores of the base model on our test set: at $\mathrm{FMR}=10^{-6}$ the threshold falls where the impostor and genuine tails overlap, so low-FMR errors are decided by the two tails.}
\label{fig:motivation}}
\makeatletter
\if@twocolumn
  \suppressfloats[t]
  \begin{figure}[t]\motivfig\end{figure}
\else
  \begin{figure}[!htb]\motivfig\end{figure}
\fi
\makeatother

\firstword{A}{face} corpus with one photograph per person is a common product of enrollment: a registry or an access-control system stores one canonical image of each person, often for millions of people. Public training sets have the opposite shape. MS1MV3~\cite{deng2019lightweight} averages about $55$ images per identity and WebFace42M~\cite{zhu2021webface260m} about $21$. The standard way to train on them is a margin-based softmax such as CosFace~\cite{wang2018cosface} or ArcFace~\cite{deng2019arcface}, a classifier over identities that relies on each class supplying several views from which variation within a person can be learnt.

Whether a single-photo corpus can help such a model depends on how the model is judged. A deployed verification system compares two images and accepts the pair when their similarity reaches a decision threshold. The false match rate (FMR) is the share of different-person (impostor) pairs that reach the threshold, and the false non-match rate (FNMR) is the share of same-person (genuine) pairs that fall below it. A system fixes the threshold that gives a target FMR, typically one in $10^{5}$ or $10^{6}$, and its accuracy is the FNMR at that threshold; lower is better. A single-photo corpus contains millions of impostor pairs and not one genuine pair, so it carries information about one side of this trade-off only (\cref{fig:motivation}a). At a low FMR the trade-off is decided in the tails: the threshold sits where the highest impostor scores meet the lowest genuine scores (\cref{fig:motivation}b), so a model improves there only by lowering the first or raising the second.

Existing work leaves two problems open for this kind of data. The first problem is the data itself. Methods for long-tailed face data target identities with few images, which usually means several~\cite{zhang2017range,yin2019feature,zhong2019unequal}; studies of training with few images per identity start at two images~\cite{du2020sst,zhu2019bisample}; and the one-shot identities of the MS-Celeb-1M low-shot setting are judged by closed-set identification~\cite{guo2017oneshot}. We found no study of what happens to FNMR at a low FMR when a strong pretrained model is trained further on identities that have exactly one photograph, nor of how such identities should enter the training. The obvious recipe adds every single-photo identity as one more class and trains with the margin softmax unchanged. We call this recipe naive training, or Naive for short. It is the reference throughout the paper.

The second problem is the objective. A margin softmax compares each sample with its own negative classes, and nothing in it names the FMR at which the system will run. Objectives that name an operating point exist in learning theory, for instance the miss rate at a bounded false-alarm rate~\cite{scott2005np,kumar2021implicit}, but they are formulated for labelled examples of two classes, not for pairs of images scored by the network being trained. In face recognition such objectives either add a penalty for fairness~\cite{xu2021cifp}, or build same-person and different-person pairs between the batch and a memory of stored features and count, through a sigmoid, the pairs on the wrong side of one threshold~\cite{liu2022anchorface}. Such a loss acts at one operating point, whereas a deployed system is assessed over a range of them. Its genuine pairs also need a stored feature of another image of the person, and a single-photo identity has no second photograph. An objective for single-photo data should therefore cover a stated range of FMR and should give every image a genuine score without a second photograph.

We examine both problems on public data before proposing a method. The base model is the public ResNet-100 trained on MS1MV3, and the single-photo identities are WebFace42M identities screened against its training set. When the base model is fine-tuned on $20{,}000$ such identities with naive training, FNMR at $\mathrm{FMR}=10^{-6}$ rises by about half a point, whereas the same identities with eight photographs each lower it. For the second problem, we compute where a softmax with the usual scale of $64$ places its weight over the impostor scores of the base model. Most of the weight falls on impostors whose FMR lies in a hundredfold range around $1/N$, where $N$ is the number of negative classes. The operating point of the softmax is thus a by-product of the class count and not a choice.

Based on these two observations, we propose a way to train on single-photo identities and a loss, QGap, that is tied to stated FMR levels (\cref{fig:overview}). The training recipe rests on the classifier head, the last layer of the network, which holds one weight vector per training identity; we call this vector the class centre. A single-photo identity gets a class centre like any other identity, started from the base model's embedding of its photograph, and augmented views of the photograph are scored against that centre. The centre gives the identity a genuine score at every visit. QGap is added to the margin softmax. Its impostor scores are cosines between the embeddings of the current batch and a queue of embeddings from recent steps, which is the type of score on which FMR is defined. From these scores QGap takes the mean of the highest fraction $\alpha_1$ and the mean of the highest fraction $\alpha_2$, where $\alpha_2<\alpha_1$ and both fractions are expressed in units of FMR. QGap subtracts the mean of the lowest genuine scores of the batch from the first mean and then minimises the result.

\begin{figure*}[t]
\centering
\resizebox{\overviewwidth}{!}{\input{fig/overview_tikz}}
\caption{Overview of one training step. A multi-image set and a single-photo set enter one backbone, and a fresh augmented view of each single photograph serves as a positive of its class. The classifier head holds one class centre $\vw_j$ for each identity and gives the classification loss $\Lcls$ and the genuine cosines $c_{iy_i}$. A queue holds the embeddings of the last $T$ steps without gradient. The batch is paired with the queue, pairs of the same identity are excluded, and the remaining scores $u_{ik}$ are impostor scores between two samples. Their top fractions $\alpha_1$ and $\alpha_2<\alpha_1$ have means $\tau_1$ and $\tau_2$, and $\gamma$ is the mean of the lowest fraction $\varphi$ of genuine cosines. The quantile-gap loss $\Lgap$ widens the gap between $\gamma$ and $\tau_1$ and lowers $\tau_2$. Thumbnails are synthetic (DigiFace-1M~\cite{bae2023digiface}) and depict no real person.}
\label{fig:overview}
\end{figure*}

We evaluate on $100{,}000$ further WebFace42M identities screened against the training set of the base model. Each of those identities has four images, and we score all pairs. Hyper-parameters are selected on $50{,}000$ separate validation identities, and a second held-out pool of $100{,}000$ identities, which took part in no hyper-parameter selection, repeats the test. We also evaluate on IJB-C and IJB-B~\cite{maze2018ijbc,whitelam2017ijbb}. The threshold at $\mathrm{FMR}=10^{-7}$ is set by about $8{,}000$ impostor pairs, so labels that belong to one person are merged in the training set before training (\cref{sec:setup}). In mixed training on MS1MV3 plus $200{,}000$ single-photo identities, naive training already reduces FNMR at $\mathrm{FMR}=10^{-6}$ by $0.51$ points compared with MS1MV3 alone, and QGap reduces it by a further $0.98$ points. Compared with a re-implementation of the queue-based method AnchorFace~\cite{liu2022anchorface} that we tuned in the same way, QGap is better by $0.29$ points at this operating point and by $0.17$ points at $\mathrm{FMR}=10^{-7}$ over three training seeds, and the second pool gives $0.29$ and $0.18$ points. Our contributions are:

\begin{itemize}\itemsep0pt
\item A study of training on single-photo identities and a recipe that follows from it. Used alone with the margin softmax, single-photo identities raise FNMR at low FMR; as classes with imprinted centres and augmented positives, mixed into a multi-image set, they lower it with a ResNet-100 base model (\cref{sec:single,sec:main}).
\item QGap, a quantile-gap loss that takes tail means of sample-to-sample impostor scores at two stated FMR levels and the mean of the lowest genuine scores from the classifier head, so that it applies to identities with one photograph (\cref{sec:pool,sec:loss,sec:risk}).
\end{itemize}
\ifcompact\ifjournal\section{Related Work}
\label{sec:related}

\textbf{Margin softmax and shared thresholds.} CosFace~\cite{wang2018cosface} and ArcFace~\cite{deng2019arcface} add a margin to the target logit of a cosine softmax, AdaFace~\cite{kim2022adaface} makes the margin depend on the feature norm, and Partial FC~\cite{an2022partialfc} scales these losses to millions of classes. Each sample is compared with its own negative classes, so no threshold is shared across samples. Xu et al.~\cite{xu2021cifp} penalise the false positive rate of each instance at a threshold read from one batch, for fairness. Liu et al.~\cite{liu2022oneface} estimate one threshold from a queue of features to align domains, and Zhou et al.~\cite{zhou2023uniface} and Zhang et al.~\cite{zhang2024tcm} train for a consistent threshold. These works show that a shared threshold can be estimated during training, but they do not minimise the false non-match rate (FNMR) at a stated low false match rate (FMR).

\textbf{Objectives at a target FMR.} Neyman--Pearson classification minimises the miss rate under a bound on the false-alarm rate~\cite{scott2005np}, and later work optimises accuracy at the top quantile of scores~\cite{boyd2012top} or treats the threshold of a rate constraint as an implicit function of the parameters~\cite{kumar2021implicit}. These methods are formulated for labelled examples of two classes, not for pairs scored by the network being trained. In face recognition the closest objective is AnchorFace by Liu et al.~\cite{liu2022anchorface}. It keeps a memory of recent features, forms sample-to-sample pairs between the batch and this memory, reads an anchor threshold from the impostor pairs and replaces the indicator functions of the accept rates with sigmoids around it. QGap takes the same impostor pairs. It differs in three ways. Its impostor term is the mean of the scores above a level, a convex upper bound of the threshold that needs no temperature (\cref{sec:risk}); it combines two FMR levels instead of one anchor; and its genuine term is the mean of the lowest sample-to-centre cosines, which every sample has, whereas the genuine pairs of AnchorFace match a sample with stored features of its identity, and for a single-photo identity these can only be augmented views of the same photograph.

\textbf{Partial AUC and tail means.} The mean of a distribution beyond a quantile, the conditional value at risk (CVaR), bounds that quantile from above and can be minimised in convex form~\cite{rockafellar2000cvar}. Bai et al.~\cite{bai2020pauc} optimise the partial AUC for speaker verification with a hinge on the top $10^{-3}$ to $10^{-2}$ of the negatives in a batch, Zhu et al.~\cite{zhu2022sopa} show that the mean loss over the highest negatives estimates the one-way partial AUC, Yang et al.~\cite{yang2022twoway} optimise the two-way partial AUC, which also restricts the positives to their lowest scores, and Yao et al.~\cite{yao2022rangepauc} optimise the partial AUC over a range of rates. One batch holds too few negatives to reach $10^{-5}$ or below, and a hinge gives no gradient once a pretrained model separates the pair by the margin. QGap belongs to this family. It uses tail means with a linear gap at levels two to three orders of magnitude deeper than Bai et al., and a queue makes these depths estimable.

\textbf{Long-tailed data and single samples per person.} Weight imprinting~\cite{qi2018imprint} sets a new class weight from the embedding of its samples, and DocFace~\cite{shi2019docface} applies a dynamic variant of it to ID-document photographs matched with selfies. We found no study of how identities with exactly one photograph should enter the fine-tuning of a strong pretrained model judged by FNMR at FMR from $10^{-4}$ to $10^{-7}$.
\fi\else
\fi\section{Method}
\label{sec:method}

\subsection{Setting and notation}
\label{sec:setting}

Let $f_\theta$ be the backbone and let the classifier head hold one weight
vector $\vw_j$, the class centre, for each of $N$ training identities. A step
processes a batch of $B$ images $x_i$ with labels $y_i$. We write
$\vz_i=f_\theta(x_i)/\lVert f_\theta(x_i)\rVert$ for the embedding of image
$i$, normalised to unit length. The head computes the cosine matrix
\begin{equation}
c_{ij}=\frac{\vz_i^{\top}\vw_j}{\lVert\vw_j\rVert},
\qquad i=1,\dots,B,\quad j=1,\dots,N .
\label{eq:cos}
\end{equation}
We call $c_{i y_i}$ the genuine cosine of sample $i$. Margin-based softmax
losses are computed from this matrix and differ only in how they modify the
genuine cosine. With $\theta_{ij}=\arccos c_{ij}$, they share the form
\begin{equation}
\begin{aligned}
\Lcls&=-\frac{1}{B}\sum_{i=1}^{B}\log
\frac{e^{s\,\psi_i}}{e^{s\,\psi_i}+\sum_{j\neq y_i}e^{s\,c_{ij}}},\\
\psi_i&=\cos\!\big(\theta_{iy_i}+a_i\big)-b_i ,
\end{aligned}
\label{eq:cls}
\end{equation}
where $s$ is the scale, $a_i$ an angular margin and $b_i$ an additive margin.
CosFace~\cite{wang2018cosface} sets $a_i=0$ and $b_i=m$ for a constant $m$, and
ArcFace~\cite{deng2019arcface} sets $a_i=m$ and $b_i=0$.
AdaFace~\cite{kim2022adaface} makes both margins depend on the norm of the
embedding. We refer to \cref{eq:cls} with any
of these margins as the classification loss. QGap does not depend on the choice
of margin, because it uses embeddings and cosines before any margin is applied.

Whatever the margin, \cref{eq:cls} compares each sample only with the class
centres of its own row. An FMR, in contrast, is defined by one threshold over
all pairs of images. An objective tied to an FMR therefore needs a large set of
impostor scores that share a threshold, and the next subsection builds it.

\subsection{Impostor scores from a queue of embeddings}
\label{sec:pool}

At test time a score is the cosine between the embeddings of two images. QGap
uses scores of the same kind during training. It keeps a first-in-first-out
queue that holds the embeddings of the last $T$ steps together with their
labels. Let $\mathbf{m}_k$ and $y'_k$, for $k=1,\dots,BT$, be the embeddings and
labels in the queue at the start of a step. The step computes the pair scores
\begin{equation}
u_{ik}=\vz_i^{\top}\mathbf{m}_k ,\qquad i=1,\dots,B,\quad k=1,\dots,BT ,
\label{eq:pairs}
\end{equation}
and keeps the impostor pairs
$\mathcal{P}=\{(i,k): y_i\neq y'_k\}$, whose number we denote by $n$. Pairs of
the same identity are excluded and play no part in the loss. After the loss has
been computed, the embeddings of the batch are appended to the queue and the
oldest step is dropped. Queue entries are stored without gradient, so the
gradient of a pair score reaches the backbone through $\vz_i$ only.

The queue is there to make low FMR levels reachable. A level $\alpha$ is
estimated from the $\alpha n$ highest of the $n$ impostor scores. For example, a
batch of $500$ images paired with itself gives about $2.5\times10^{5}$ ordered
pairs, of which two or three lie above the threshold at $\alpha=10^{-5}$. With a
queue of $1{,}000$ steps the same batch gives $2.5\times10^{8}$ pairs and
$2{,}500$ above that threshold. The price is the storage of $BT$ embeddings and
one matrix product of size $B\times BT$ per step. A further cost is that queued
embeddings were produced by earlier parameters. They serve as fixed reference
points for the current batch, and the queue length bounds how old they can be.

\subsection{The quantile-gap loss}
\label{sec:loss}

The loss is built from tail means of the impostor pair scores at $K$ levels and
one tail mean of the genuine cosines. Let $\alpha_1>\alpha_2>\dots>\alpha_K$ be FMR levels. For level $l$, let
$k_l=\lceil\alpha_l n\rceil$, let the threshold $q_l$ be the $k_l$-th largest
score among the impostor pairs $\mathcal{P}$ of the step, and let
$\mathcal{I}_l=\{(i,k)\in\mathcal{P}: u_{ik}\ge q_l\}$ be the pairs at or above
it. The impostor tail mean of level $l$ is
\begin{equation}
\tau_l=\frac{1}{|\mathcal{I}_l|}\sum_{(i,k)\in\mathcal{I}_l}u_{ik} .
\label{eq:tau}
\end{equation}
The thresholds are exact order statistics of the current step's pairs, and the
tails are nested, $\mathcal{I}_K\subset\dots\subset\mathcal{I}_1$. On the genuine
side, let $\mathcal{G}$ be the $\lceil\varphi B\rceil$ samples with the lowest
genuine cosine in the batch, and
\begin{equation}
\gamma=\frac{1}{|\mathcal{G}|}\sum_{i\in\mathcal{G}}c_{iy_i}
\label{eq:gamma}
\end{equation}
their mean. The quantile-gap loss and the training objective are
\begin{equation}
\Lgap=s\Big[\lambda_1(\tau_1-\gamma)+\sum_{l=2}^{K}\lambda_l\,\tau_l\Big],
\qquad \mathcal{L}=\Lcls+\Lgap ,
\label{eq:gap}
\end{equation}
with the scale $s$ of \cref{eq:cls} and non-negative weights $\lambda_l$. Which
pairs belong to the tails and which samples to $\mathcal{G}$ is decided without
gradient; the gradient flows through the selected scores. The method we call
QGap is the instance $K=2$,
\begin{equation}
\Lgap=s\,\big[\lambda_1(\tau_1-\gamma)+\lambda_2\,\tau_2\big] ,
\label{eq:gap2}
\end{equation}
and QGap-1L is the instance $K=1$, in which the second term is absent.

The parts of \cref{eq:gap} have the following reasons.
\textbf{Genuine side from the head.} The genuine side of the surrogate is given by the cosine of a sample with its own class centre, rather than with a second sample. A single-photo identity has no second photograph with which to form a genuine pair, whereas its class centre yields a genuine cosine at every visit (\cref{sec:single}). The same holds for a multi-image identity that happens to have no other image in the queue.

\textbf{Two sides.} The first level of the surrogate is a gap between two tails. A term on the impostor tail alone can be lowered by lowering all scores, genuine ones included, and a term on the genuine tail alone does not act at the target FMR.

\textbf{A linear gap.} The usual surrogate in the partial-AUC literature is a hinge function, which is zero once a genuine score clears the threshold by a margin. On the training identities of a pretrained model almost every genuine cosine already does, so a hinge has almost no gradient to give; our first version had this form and stayed inactive for this reason. A linear gap keeps both tails under pressure however far apart they are, and $\lambda_1$ sets the size of that pressure relative to the classification loss.

\textbf{Deeper levels without a genuine term.} The levels $l\ge2$ add weight to the highest impostor pairs and nothing else. The genuine tail is already pulled up by the first level, and its weight $\lambda_1$ is kept as a separate setting.

\ifcompact\else\begin{algorithm}[t]
\caption{Training with QGap ($K$ levels; QGap uses $K=2$).}
\label{alg:step}
\begin{algorithmic}[1]
\Require pretrained backbone $f_\theta$; multi-image set and single-photo set
         with $N$ identities in total; levels $\alpha_1>\dots>\alpha_K$ with
         weights $\lambda_1,\dots,\lambda_K$; genuine fraction $\varphi$; queue
         length $T$ (steps); warm-up $W$ (steps); scale $s$ and margins of
         $\Lcls$
\Ensure fine-tuned $\theta$
\Statex \textbf{Initialisation}
\State $\vw_j\gets$ normalised mean of the embeddings of the images of identity
       $j$ \Comment{imprint; one image for a single-photo identity}
\State queue $\mathcal{Q}\gets$ empty, at most $T$ entries
\Statex \textbf{For each step} $t=1,2,\dots$
\State draw a batch $\{(x_i,y_i)\}_{i=1}^{B}$ from the union of the two sets;
       replace each single photograph by a fresh augmented view
\State $\vz_i\gets f_\theta(x_i)/\lVert f_\theta(x_i)\rVert$;\quad
       $c_{ij}\gets\vz_i^{\top}\vw_j/\lVert\vw_j\rVert$ for all $i,j$
       \Comment{\cref{eq:cos}}
\State $\Lcls\gets$ classification loss on $c$ \Comment{\cref{eq:cls}}
\If{$t\le W$ or $\mathcal{Q}$ is empty}
  \State $\Lgap\gets0$
\Else
  \State $\{(\mathbf{m}_k,y'_k)\}\gets$ all embeddings and labels in $\mathcal{Q}$
  \State $u_{ik}\gets\vz_i^{\top}\mathbf{m}_k$ for all $i,k$ \Comment{\cref{eq:pairs}}
  \State $\mathcal{P}\gets\{(i,k):y_i\ne y'_k\}$;\quad $n\gets|\mathcal{P}|$
  \For{$l=1,\dots,K$} \Comment{selection without gradient}
    \State $k_l\gets\lceil\alpha_l n\rceil$;\quad $q_l\gets$ the $k_l$-th
           largest of $\{u_{ik}:(i,k)\in\mathcal{P}\}$
    \State $\mathcal{I}_l\gets\{(i,k)\in\mathcal{P}:u_{ik}\ge q_l\}$;\quad
           $\tau_l\gets$ mean of $u_{ik}$ over $\mathcal{I}_l$ \Comment{\cref{eq:tau}}
  \EndFor
  \State $\mathcal{G}\gets$ the $\lceil\varphi B\rceil$ samples with the lowest
         $c_{iy_i}$;\quad $\gamma\gets$ their mean \Comment{\cref{eq:gamma}}
  \State $\Lgap\gets s\,[\lambda_1(\tau_1-\gamma)+\sum_{l\ge2}\lambda_l\tau_l]$
         \Comment{\cref{eq:gap}}
\EndIf
\State update $\theta$ and all $\vw_j$ with $\nabla(\Lcls+\Lgap)$; the gradient of
       $\Lgap$ reaches $\vz_i$ through the pairs in $\mathcal{I}_1$ and
       $\vz_i,\vw_{y_i}$ through the samples in $\mathcal{G}$
\State append $\{(\vz_i,y_i)\}_{i=1}^{B}$ to $\mathcal{Q}$ without gradient; if
       $\mathcal{Q}$ holds more than $T$ steps, drop the oldest
\end{algorithmic}
\end{algorithm}
\fi

\subsection{Tail means as risk measures}
\label{sec:risk}

The form of \cref{eq:gap} follows from two standard results on tail means, which
we state here together with what they do not provide.

\textbf{One level targets one operating point.} The mean of the highest
fraction $\alpha$ of a set of scores is known as their conditional value at
risk (CVaR) at level $\alpha$~\cite{rockafellar2000cvar}. Two of its properties
matter here. It is never smaller than the threshold above which it is taken,
\begin{equation}
\tau_l\;\ge\;q_l ,
\label{eq:bound}
\end{equation}
and it is a convex function of the scores, whereas the threshold itself is not.
The threshold $q_1$ is the decision threshold at $\mathrm{FMR}=\alpha_1$ on the
impostor pairs of the step, and the FNMR at that FMR is the share of genuine
scores below it. Lowering $\tau_1$ thus lowers an upper bound on the threshold,
and raising $\gamma$ raises the genuine scores that are closest to it. The gap
$\tau_1-\gamma$ is in this sense a surrogate for the FNMR at one operating
point. It is not a bound on the FNMR.

\ifcompact The deepest usable level is limited by the number of impostor pairs per step, and the levels and weights are chosen empirically.\else\textbf{The limit on depth.} Level $l$ is estimated from $k_l=\alpha_l n$
pairs per step, and each of them carries the gradient weight $s\lambda_l/k_l$.
As the level deepens, fewer pairs determine $\tau_l$, its variance from step to
step grows, and each pair is moved harder. The deepest usable level therefore
depends on the number of impostor pairs per step, that is, on the batch size
and the queue length. The paragraph on the depth of the second level below
reports where this limit lies in our setting.

\textbf{What is not derived.} These results give the form of the loss and not
its settings. The levels $\alpha_l$, the weights $\lambda_l$ and the fraction
$\varphi$ were chosen empirically (\cref{sec:setup,sec:ablation}).
\fi

\subsection{Training on single-photo identities}
\label{sec:single}
A single-photo identity is treated as a class like any other class. Three provisions make this approach work. First, the class centre is initialised from the pretrained model's embedding of the photograph, normalised to unit length. This is called weight imprinting~\cite{qi2018imprint,shi2019docface}. A randomly initialised row that is visited only a few times cannot reach a useful position, so this initialisation is important; without it, fine-tuning fails.

Second, every time the single photograph is drawn, a fresh augmented view of it is produced. The genuine cosine of a single-photo sample is then the cosine between this augmented view and the centre of its own class. The model therefore sees a new version of the photograph at every visit.

Third, the single-photo identities are mixed into a multi-image set, so that every batch includes both types of identities. The multi-image identities provide variation within a person that is real and not synthetic.

With these three provisions in place, single-photo identities appear on both sides of \cref{eq:gap}. Their embeddings go into the queue and form impostor pairs with all other identities. This adds identities to the impostor tail that the multi-image set alone would not contain. Their augmented views are candidates for $\mathcal{G}$, and the genuine side of the loss acts on them whenever they rank among the lowest genuine cosines in the batch.

The same three provisions without $\Lgap$ define the reference condition of our experiments. We call this setup Naive. In Naive, single-photo identities are added as classes with imprinted centres and augmented views, and the model is trained with the classification loss of \cref{eq:cls} alone. Naive and QGap thus differ only in the loss.

\ifcompact\else\subsection{Variants and relation to AnchorFace}
\label{sec:relation}

\textbf{QGap-Centre.} The ablation QGap-Centre is our first version of the
loss, with one level and impostor scores taken from the head instead of the
queue; \cref{app:relation} describes it.

\textbf{AnchorFace.} AnchorFace~\cite{liu2022anchorface} also pairs the batch
with stored embeddings of earlier steps and takes a threshold as a quantile of
the impostor pairs. QGap shares this construction and differs in three
respects. The impostor term is a tail mean above the threshold and not a
sigmoid count around it, which removes the temperature and gives the term the
properties of \cref{sec:risk}. Several levels can be combined. And the genuine
term is the lowest fraction of sample-to-centre cosines, which exists for an
identity with a single photograph, whereas AnchorFace takes its genuine scores
from sample pairs. \cref{app:relation} also relates one level of the loss to
the two-way partial AUC~\cite{yang2022twoway}.
\fi

  \section{Experiments}
\label{sec:experiments}

\ifcompact
\else
The experiments address six questions. (i) When training uses only single
photographs, how much performance is lost, and at which false match rates does
a classification loss exert the strongest pressure (\cref{sec:diag})? (ii) What
does QGap contribute beyond the classification loss alone (\cref{sec:main})?
(iii) Which components of QGap account for the improvement
(\cref{sec:ablation})? (iv) How does QGap compare with a tuned objective that
targets a specific operating point, and with other objectives that weight hard
pairs (\cref{sec:baselines,sec:more})? (v) Does the gain depend on the
identities having one photograph, or on their source
(\cref{sec:multi})? (vi) Do the trends
persist across other settings, seeds, 1:N identification and training from
scratch, and what is the
computational cost (\cref{sec:general})? (vii) Does the comparison hold on
fresh identities that were scored only once, after every choice had been made
(\cref{sec:fresh})? We begin by describing the data, experimental conditions,
and evaluation protocol.
\fi

\subsection{Setup}
\label{sec:setup}

\textbf{Base model.} All runs start from the publicly released ResNet-100 model
trained with ArcFace on MS1MV3~\cite{deng2019arcface,deng2019lightweight}, which
contains $93{,}431$ identities. We refer to this checkpoint as \emph{Base} when
it is evaluated without additional fine-tuning.

\textbf{Held-out identities.} Both the single-photo training identities and the
test identities are screened against the training set of Base. We sample them from
WebFace42M~\cite{zhu2021webface260m}, restricting to a pool of approximately
$1.15$ million identities that (i) are not flagged by an overlap audit against
MS1MV3 and (ii) have more than eight images. All identity sets
used below are drawn from this pool and are disjoint by identity label, with
one exception: the $900{,}000$ single-photo identities
include the fresh pool defined below, so those runs are scored on the main
test set only. A \emph{single-photo identity} is formed by retaining one image and
discarding the remaining images.

\textbf{Test sets.} A further $150{,}000$ held-out identities with four images
each are split by a hash of their label into a \emph{validation set} of
$50{,}000$ identities, used only to select hyper-parameters, and a \emph{main
test set} of $100{,}000$ identities. We score all pairs among the $400{,}000$
images of the main test set, resulting in $8.0\times10^{10}$ impostor pairs
and $600{,}000$ genuine pairs. For a target false match rate (FMR), the
decision threshold is set on the impostor pairs of the model under test; the
false non-match rate (FNMR) is the fraction of genuine pairs falling below this
threshold. We report FNMR (\%) for
$\mathrm{FMR}\in\{10^{-4},\dots,10^{-7}\}$ and treat $10^{-6}$ as the primary
operating point. At $10^{-7}$ the threshold is determined by approximately
$8{,}000$ impostor pairs, and we therefore do not report lower operating
points. A second held-out pool of $100{,}000$ further identities with four
images each, which took part in no hyper-parameter selection, is scored in the
same way; we call it the \emph{fresh pool}.

\ifjournal
Two additional test sets do not share the source of the single photographs. IJB-C~\cite{maze2018ijbc} and IJB-B~\cite{whitelam2017ijbb} are evaluated using the 1:1 template protocol; at $\mathrm{FMR}=10^{-5}$ their thresholds are determined by only about $156$ and $80$ impostor pairs, so we rank methods on them at $10^{-4}$ and $10^{-5}$ only (supplement).
\else
Two additional test sets do not share the source of the single photographs,
and both are much smaller than the main test set. IJB-C~\cite{maze2018ijbc} is
evaluated using the 1:1 template protocol, which has $15{,}638{,}932$ impostor
and $19{,}557$ genuine template pairs from $3{,}531$ subjects. At
$\mathrm{FMR}=10^{-5}$ its threshold is therefore determined by about $156$
impostor pairs, against $800{,}000$ on the main test set, and at $10^{-6}$ by
about $16$, so results at $10^{-6}$ are indicative only. One genuine pair moves
FNMR by $0.005$ points. IJB-B~\cite{whitelam2017ijbb} has $8{,}000{,}000$
impostor and $10{,}270$ genuine template pairs from $1{,}845$ subjects under the
same protocol; we report it at $10^{-4}$ and $10^{-5}$, where its threshold
rests on about $800$ and $80$ impostor pairs. IJB results come from one seed
and have no intervals.

\fi

\textbf{Duplicate labels.} One person can hold two labels in the training
set. We merge such duplicate labels before training, and all methods are trained
on the same cleaned labels. The validation and test identities are not changed.
The main comparison (\cref{sec:main}) uses the cleaned labels. The ablations and
the further settings use the original labels, which their tables state.

\textbf{Training settings.} In the \emph{single-photo-only} setting, Base is
fine-tuned on $20{,}000$ single-photo identities (and no additional data) for
$26$ steps. In \emph{mixed training}---the default unless stated otherwise---Base
is fine-tuned on MS1MV3 jointly with $S$ single-photo identities (default
$S=200{,}000$). All runs use a CosFace classification loss and a single GPU; the
remaining training settings are not reported.

\textbf{Conditions.} Conditions differ in the additional loss term applied
alongside the classification loss. \emph{MS-only} uses MS1MV3 only, with the
classification loss. \emph{Naive} adds single-photo identities as additional
classes and still uses only the classification loss (\cref{sec:single}); it is
the primary reference condition. \emph{QGap} denotes our method
(\cref{eq:gap2}). \emph{AnchorFace}~\cite{liu2022anchorface}
is a published objective with a threshold shared across samples; it is our
re-implementation. AnchorFace is reported both
with its default settings and after tuning (tuned). Unless stated otherwise,
QGap uses $\alpha_1=10^{-5}$, $\lambda_1=0.5$, $\alpha_2=10^{-6}$,
$\lambda_2=0.25$, $\varphi=0.2$, and a queue length of $1{,}000$ steps.

\textbf{Selection of hyper-parameters.} Hyper-parameters for QGap-1L, QGap, and
AnchorFace are selected on the validation set. The names ``(tuned)'' and
``QGap'' below refer to the settings selected in this way. The search and the
selected values beyond the defaults stated above are not reported.

\ifjournal\else
\fi

\ifcompact \textbf{Intervals and seeds.} The main comparison has three seeds per method, and its $95\%$ intervals come from a paired bootstrap that resamples test identities and training seeds together; its bootstrap $p$-values are corrected with the Holm procedure~\cite{holm1979simple}. All other intervals are $95\%$ identity-level paired bootstrap intervals of one seed; four further settings have three seeds: $S=20{,}000$, ResNet-50 and ResNet-34, and $S=900{,}000$.\else\textbf{Intervals and seeds.} For the main test set we report $95\%$ intervals
from an identity-level paired bootstrap with $1{,}000$ replicates, in which
each model's threshold is re-estimated from its own impostor tail. The
intervals describe the sampling of test identities and not the variation
between training runs, which we report through seeds. Naive, QGap, QGap-1L,
QGap-Centre and AnchorFace have three seeds in mixed training with
$S=200{,}000$; Naive, QGap and AnchorFace (tuned) also have three seeds in the
three settings of \cref{tab:seeds} and with $S=900{,}000$
(\cref{tab:gencontrast}), and all other runs have one. For the first
four settings, \cref{sec:fresh,app:r4} also give intervals from a hierarchical
bootstrap that resamples the identities and the three seeds together, so that
they include the variation between training runs. The main comparison
(\cref{tab:cleanmain}) uses the same hierarchical bootstrap on the original
and on the cleaned labels.
\fi

\ifcompact\else\subsection{Diagnosis: single photographs and the softmax}
\label{sec:diag}

Two experiments motivate the method, and \cref{app:diag} reports them in full.

\textbf{What single photographs cost.} We fine-tune Base on the same
$20{,}000$ held-out identities with $k$ images each, for $k$ of $1$, $2$, $4$
and $8$, using the classification loss only. With one image per identity, FNMR
at $\mathrm{FMR}=10^{-6}$ rises by $0.51$ points on a diagnostic test set, and
the interval excludes zero. With eight images it falls by $0.84$ points
(\cref{tab:k}). On the main test set the same single-photo-only fine-tuning
gives $11.59\%$ against $11.10\%$ for Base, and adding the earlier variant
QGap-Centre brings it back to $11.01\%$ (\cref{tab:single}). Fine-tuning on
single photographs alone therefore makes the model worse under the
classification loss, and a quantile-gap loss removes that cost.

\textbf{Where a softmax applies its pressure.} In \cref{eq:cls} a negative
with cosine $c$ receives gradient in proportion to $e^{sc}$. We draw $N$
negatives for one sample from the impostor scores of Base and record how this
weight is distributed over FMR. For $N=10^{5}$ and $s=64$, $80\%$ of the weight
lies between FMR $10^{-4}$ and $10^{-6}$, and the peak moves by a factor of ten
in FMR whenever $N$ grows tenfold (\cref{fig:tilt}). A softmax over $N$ classes
therefore places most of its weight within a factor of ten of the FMR $1/N$ per sample at both scales that we tested. QGap
instead takes its levels as inputs and its thresholds from all impostor pairs
of a step.
\fi

\subsection{Main results}
\label{sec:main}

\begin{table*}[t]
\centering\footnotesize
\setlength{\tabcolsep}{4pt}
\caption{Mixed training with $200{,}000$ single-photo identities, three seeds
per method. We report FNMR (\%) as mean $\pm$ standard deviation over the seeds
on the main test set ($100{,}000$ held-out WebFace42M identities) and on the
fresh pool ($100{,}000$ further identities that took part in no
hyper-parameter selection), each with $8.0\times10^{10}$ impostor pairs. Paired differences are in points
between means over the seeds, with $95\%$ intervals from a bootstrap that
resamples identities and seeds; negative values favour QGap. Bold indicates the
lowest value in each column; Base was not evaluated on the fresh
pool.}
\label{tab:cleanmain}
\adjustbox{max width=\textwidth}{\begin{tabular}{@{}lcccccccc@{}}
\toprule
 & \multicolumn{4}{c}{main test set, at FMR} & \multicolumn{4}{c}{fresh pool, at FMR} \\
\cmidrule(lr){2-5}\cmidrule(l){6-9}
method or contrast & $10^{-4}$ & $10^{-5}$ & $10^{-6}$ & $10^{-7}$ & $10^{-4}$ & $10^{-5}$ & $10^{-6}$ & $10^{-7}$ \\
\midrule
\multicolumn{9}{@{}l}{\emph{FNMR (\%), cleaned training labels (main comparison), mean $\pm$ standard deviation over three seeds}} \\
Base (no fine-tuning) & 3.14 & 6.29 & 11.10 & 17.59 & \multicolumn{4}{c}{---} \\
Naive & 3.19{\scriptsize$\pm$0.01} & 6.17{\scriptsize$\pm$0.02} & 10.65{\scriptsize$\pm$0.04} & 16.56{\scriptsize$\pm$0.04} & 3.20{\scriptsize$\pm$0.01} & 6.27{\scriptsize$\pm$0.01} & 10.80{\scriptsize$\pm$0.03} & 16.67{\scriptsize$\pm$0.02} \\
AnchorFace (tuned) & 3.20{\scriptsize$\pm$0.01} & 5.92{\scriptsize$\pm$0.01} & 9.96{\scriptsize$\pm$0.01} & 15.39{\scriptsize$\pm$0.02} & 3.23{\scriptsize$\pm$0.00} & 6.01{\scriptsize$\pm$0.02} & 10.11{\scriptsize$\pm$0.02} & 15.60{\scriptsize$\pm$0.02} \\
QGap & \textbf{2.96}{\scriptsize$\pm$0.01} & \textbf{5.62}{\scriptsize$\pm$0.02} & \textbf{9.67}{\scriptsize$\pm$0.02} & \textbf{15.22}{\scriptsize$\pm$0.03} & \textbf{2.99}{\scriptsize$\pm$0.01} & \textbf{5.70}{\scriptsize$\pm$0.01} & \textbf{9.81}{\scriptsize$\pm$0.03} & \textbf{15.41}{\scriptsize$\pm$0.01} \\
\midrule
\multicolumn{9}{@{}l}{\emph{paired differences (points), cleaned training labels}} \\
QGap $-$ AnchorFace (tuned) & $-0.25$ & $-0.30$ & $-0.29$ & $-0.17$ & $-0.25$ & $-0.31$ & $-0.29$ & $-0.18$ \\
 & {\scriptsize$[-0.26,-0.23]$} & {\scriptsize$[-0.32,-0.27]$} & {\scriptsize$[-0.32,-0.26]$} & {\scriptsize$[-0.27,-0.09]$} & {\scriptsize$[-0.26,-0.23]$} & {\scriptsize$[-0.33,-0.29]$} & {\scriptsize$[-0.33,-0.26]$} & {\scriptsize$[-0.34,-0.09]$} \\
QGap $-$ Naive & $-0.23$ & $-0.55$ & $-0.98$ & $-1.34$ & $-0.22$ & $-0.57$ & $-0.99$ & $-1.26$ \\
 & {\scriptsize$[-0.25,-0.22]$} & {\scriptsize$[-0.57,-0.53]$} & {\scriptsize$[-1.02,-0.95]$} & {\scriptsize$[-1.46,-1.24]$} & {\scriptsize$[-0.23,-0.20]$} & {\scriptsize$[-0.59,-0.55]$} & {\scriptsize$[-1.03,-0.95]$} & {\scriptsize$[-1.36,-1.15]$} \\
\bottomrule
\end{tabular}
}
\end{table*}

\ifcompact\else\begin{table*}[t]
\centering\footnotesize
\setlength{\tabcolsep}{6pt}
\caption{Paired differences in FNMR (points) on the main test set in mixed
training with $200{,}000$ single-photo identities, with $95\%$
identity-bootstrap intervals. Negative means the first condition is better.
Rows with three seeds compare runs of the same seed. Original training labels.}
\label{tab:contrast}
\adjustbox{max width=\textwidth}{\begin{tabular}{@{}lcccc@{}}
\toprule
contrast & seed & \fmr{5} & \fmr{6} & \fmr{7} \\
\midrule
Naive $-$ MS-only & 2048 & $-0.32$\,{\scriptsize$[-0.35,-0.28]$} & $-0.51$\,{\scriptsize$[-0.56,-0.46]$} & $-0.95$\,{\scriptsize$[-1.10,-0.79]$} \\
\midrule
QGap $-$ Naive & 2048 & $-0.54$\,{\scriptsize$[-0.56,-0.51]$} & $-0.94$\,{\scriptsize$[-0.98,-0.90]$} & $-1.19$\,{\scriptsize$[-1.30,-1.07]$} \\
 & 1 & $-0.54$\,{\scriptsize$[-0.57,-0.52]$} & $-0.96$\,{\scriptsize$[-1.01,-0.93]$} & $-1.19$\,{\scriptsize$[-1.31,-1.08]$} \\
 & 2 & $-0.53$\,{\scriptsize$[-0.55,-0.50]$} & $-0.96$\,{\scriptsize$[-1.00,-0.92]$} & $-1.23$\,{\scriptsize$[-1.34,-1.12]$} \\
\midrule
QGap $-$ AnchorFace (tuned) & 2048 & $-0.30$\,{\scriptsize$[-0.32,-0.27]$} & $-0.28$\,{\scriptsize$[-0.31,-0.25]$} & $-0.04$\,{\scriptsize$[-0.11,+0.03]$} \\
 & 1 & $-0.29$\,{\scriptsize$[-0.31,-0.27]$} & $-0.26$\,{\scriptsize$[-0.29,-0.23]$} & $-0.00$\,{\scriptsize$[-0.07,+0.07]$} \\
 & 2 & $-0.28$\,{\scriptsize$[-0.30,-0.26]$} & $-0.27$\,{\scriptsize$[-0.30,-0.24]$} & $-0.04$\,{\scriptsize$[-0.11,+0.04]$} \\
\midrule
QGap $-$ QGap-1L (tuned) & 2048 & $+0.04$\,{\scriptsize$[+0.02,+0.05]$} & $-0.07$\,{\scriptsize$[-0.09,-0.05]$} & $-0.24$\,{\scriptsize$[-0.30,-0.18]$} \\
 & 1 & $+0.04$\,{\scriptsize$[+0.03,+0.05]$} & $-0.05$\,{\scriptsize$[-0.07,-0.03]$} & $-0.22$\,{\scriptsize$[-0.28,-0.16]$} \\
 & 2 & $+0.06$\,{\scriptsize$[+0.05,+0.08]$} & $-0.06$\,{\scriptsize$[-0.08,-0.04]$} & $-0.25$\,{\scriptsize$[-0.30,-0.18]$} \\
\midrule
AnchorFace (tuned) $-$ Naive & 2048 & $-0.24$\,{\scriptsize$[-0.26,-0.22]$} & $-0.66$\,{\scriptsize$[-0.69,-0.62]$} & $-1.15$\,{\scriptsize$[-1.25,-1.06]$} \\
QGap-1L (tuned) $-$ Naive & 2048 & $-0.57$\,{\scriptsize$[-0.60,-0.55]$} & $-0.87$\,{\scriptsize$[-0.90,-0.83]$} & $-0.95$\,{\scriptsize$[-1.05,-0.85]$} \\
QGap-1L (default) $-$ QGap-Centre & 2048 & $-0.18$\,{\scriptsize$[-0.20,-0.16]$} & $-0.14$\,{\scriptsize$[-0.17,-0.11]$} & $-0.19$\,{\scriptsize$[-0.33,-0.09]$} \\
QGap-1L (default) $-$ AnchorFace (default) & 2048 & $-0.22$\,{\scriptsize$[-0.24,-0.20]$} & $-0.32$\,{\scriptsize$[-0.34,-0.29]$} & $-0.32$\,{\scriptsize$[-0.39,-0.26]$} \\
\bottomrule
\end{tabular}
}
\end{table*}
\fi

\ifcompact\else\begin{figure}[t]
\centering
\includegraphics[width=\figwidth]{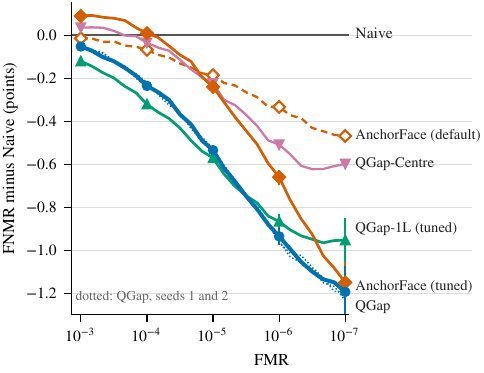}
\caption{FNMR relative to Naive on the main test set, as a function of FMR
($200{,}000$ single-photo identities, seed $2048$). Below zero is better than
Naive. Markers are the tenfold operating points; vertical bars are $95\%$
identity-bootstrap intervals at $10^{-5}$, $10^{-6}$ and $10^{-7}$ for the three
tuned methods. Original training labels.}
\label{fig:delta}
\end{figure}
\fi

\textbf{Naive helps in mixed training.} \cref{tab:cleanmain} reports
mixed-training results with $200{,}000$ single-photo identities for Naive,
AnchorFace (tuned) and QGap, each with three seeds, on the main test set and on
the fresh pool. The first observation is that when single-photo identities are added to MS1MV3 (rather than
used in isolation), the classification loss does benefit from them.
Specifically, Naive improves on Base at $\mathrm{FMR}=10^{-6}$, from $11.10\%$
to $10.65\%$ FNMR, although not at $10^{-4}$, and it is $0.51$ points better
than MS-only at $10^{-6}$. Extending MS-only to the same number of steps does
not improve performance, indicating that the gain is not
explained by additional optimisation time. We therefore treat Naive as the
primary baseline that QGap must surpass.

\textbf{QGap further improves performance.} QGap achieves lower FNMR than Naive
at every operating point in \cref{tab:cleanmain}. At $\mathrm{FMR}=10^{-6}$, the
mean FNMR over three seeds decreases from $10.65\%$ to $9.67\%$; the paired
difference is $0.98$ points with a confidence interval excluding zero. The
improvement increases from $0.55$ points at $10^{-5}$ to $1.34$ points at
$10^{-7}$, and the fresh pool agrees with the main test set within $0.08$
points. Thus, QGap provides an additional gain that exceeds the benefit
obtained from including single-photo identities alone.

\textbf{QGap outperforms a tuned AnchorFace.} AnchorFace (tuned) is the closest
published objective, with its settings selected on the same validation
identities. QGap outperforms it at all four operating points on both identity
sets. From $\mathrm{FMR}=10^{-4}$ to $10^{-7}$ the paired improvements are
$0.25$, $0.30$, $0.29$ and $0.17$ points on the main test set and $0.25$,
$0.31$, $0.29$ and $0.18$ points on the fresh pool, with intervals excluding
zero.

\ifjournal
\textbf{IJB-C and IJB-B.} Because the single-photo identities and the main test identities share a common source, some of the improvement may reflect source-specific adaptation. The IJB benchmarks do not share this source; they are scored with the original labels and one seed. On both IJB-C and IJB-B, QGap attains the lowest FNMR at $\mathrm{FMR}=10^{-4}$. At $10^{-5}$ QGap improves on Naive on IJB-C but is $0.02$ points behind AnchorFace (tuned), about four genuine pairs, and on IJB-B it is behind both Naive and AnchorFace (tuned), by $0.45$ points against the latter. Overall, the gain over Naive transfers to the IJB benchmarks at $10^{-4}$, while these sets are too small to reliably rank methods at lower false match rates (supplement).
\else
\textbf{IJB-C and IJB-B.} Because the single-photo identities and the main test
identities share a common source, some of the improvement may reflect
source-specific adaptation. The IJB benchmarks do not share this source, and
they test whether the ranking on the main test set carries over. At
$\mathrm{FMR}=10^{-4}$ it does: QGap has the lowest FNMR on both benchmarks.
At $10^{-5}$, the deepest operating point at which both benchmarks still have
dozens of impostor pairs behind the threshold, the picture differs from the main
test set. On IJB-C, QGap improves on Naive from $4.39\%$ to $4.28\%$ but is
$0.02$ points behind AnchorFace (tuned), which amounts to about four genuine
pairs. On IJB-B, QGap ($6.96\%$) is behind both Naive ($6.91\%$) and
AnchorFace (tuned) ($6.51\%$), and the gap of $0.45$ points to AnchorFace is
larger than the advantage of QGap on the main test set at the same FMR. The
comparison of default settings behaves alike: on IJB-B at $10^{-5}$,
QGap-1L (default) reaches $7.20\%$ against $6.85\%$ for AnchorFace (default).
The IJB-C columns of the other settings agree (\cref{tab:count,tab:arch}). At
$10^{-5}$, QGap improves on Naive in all ten settings, by $0.08$ to $0.30$
points, whereas against AnchorFace (tuned) it is ahead in four, level in one
and behind in five, with every difference within $0.12$ points.

These results allow two conclusions and leave one question open. The gain over
Naive carries over to a second source at $10^{-4}$, and on IJB-C also at
$10^{-5}$. The advantage over AnchorFace (tuned) at $10^{-5}$ does not appear on
either benchmark. The open question is whether this is because the IJB sets
are small or because the advantage holds only for test identities from the
source of the training identities. With thresholds that rest on $156$ and $80$
impostor pairs from $3{,}531$ and $1{,}845$ subjects, one seed and no
intervals, these benchmarks cannot decide between the two readings, and at
$10^{-6}$ we do not use IJB-C to rank methods.

\fi
\section{Conclusion}
\label{sec:conclusion}

In this paper, we study how identities with a single photograph can be used to train face recognition models for a low false match rate. Two findings about the data came first: fine-tuning a pretrained model on single photographs alone with a margin softmax loss increases FNMR, whereas adding the same kind of identities to a multi-image set of other identities decreases FNMR at low FMR, as long as each single-photo identity is a class with an imprinted centre and augmented positives. A further finding concerns the objective: a margin softmax applies its pressure at the FMR level set by the number of classes, and not at an FMR level that the user specifies.

QGap responds with a loss that names its FMR levels. It pairs each training batch with a queue of recent embeddings, computes the means of the highest impostor scores at two FMR levels, and widens the gap between the first of these two means and the mean of the lowest genuine cosines. In mixed training with $200{,}000$ single-photo identities, it decreases FNMR at $\mathrm{FMR}=10^{-6}$ by $0.98$ percentage points beyond naive training. In comparison to a tuned AnchorFace, which shares the queue of recent embeddings, and with duplicate training labels merged, QGap is better from $\mathrm{FMR}=10^{-4}$ to $10^{-7}$ over three seeds and on two held-out sets of identities, by $0.29$ points at $10^{-6}$ and $0.17$ points at $10^{-7}$. In nine further settings it is better from $10^{-4}$ to $10^{-6}$ with ResNet backbones, and neither method is consistently better at $10^{-7}$. A corpus of single photographs can therefore be put to use over a chosen range of operating points with a loss that is stated in units of FMR.

\ifjournal
The method has two practical strengths. Its settings are given in units of FMR, although they are fractions of the training pairs and still need selection, and it needs no second photograph of a person, so it can be applied to any corpus of single photographs that can be mixed with a multi-image set of other identities. Its weaknesses are these: the gains over a tuned AnchorFace are a few tenths of a point, they are shown for fine-tuned ResNets on one source, and the advantage at $\mathrm{FMR}=10^{-7}$ does not extend to every setting. 
\fi
\ifcompact\else
The method has two practical strengths. Its levels are stated as fractions of the impostor pairs of a training step, which makes them readable as FMRs, although they are not test FMRs and still need selection; and it needs no second photograph of a person, so it can be applied to any corpus of single photographs that can be mixed with a multi-image set of other identities. Its weaknesses are those of \cref{sec:limitations}. Several directions for future work follow from them. First, the comparison on other architecture families should be repeated with models pretrained by one common recipe, to separate the architecture from the pretraining. Second, the hyper-parameters should be selected again for training from scratch, the setting for which UniFace was also designed. Third, a variant found after seeing the test results made a deeper level useful with $200{,}000$ single-photo identities by leaving the highest training pairs out of the loss, and its trim and level should next be selected on validation identities. Fourth, the loss of accuracy with $900{,}000$ single-photo identities points to the balance between real and augmented variation, which a sampling schedule could control; registries with millions of people depend on resolving it. Fifth, the label cleaning of \cref{sec:clean} should be repeated with a rule chosen before any test, since the comparison at the deepest operating point changes when duplicate labels are merged. Finally, the advantage over AnchorFace should be tested on a second source with many subjects, since the IJB benchmarks are too small to confirm or reject it at $10^{-5}$.
\fi
  \ifcompact\ifjournal
\fi\else
\fi
  \ifjournal\nocite{yang2022twoway,grother2026frte1n,holm1979simple,an2021glint360k}\fi}

\compacttrue\journaltrue  
\definecolor{cvprblue}{rgb}{0.21,0.49,0.74}
\usepackage[pagebackref,breaklinks,colorlinks,allcolors=cvprblue]{hyperref}
\hypersetup{
  pdfauthor={Fu Dai},
  pdftitle={A Two-Level Quantile-Gap Loss on Sample Pairs},
  pdfsubject={},
  pdfkeywords={},
  pdfcreator={},
  pdfproducer={},
}
\pdftrailerid{}
\newcommand{\paperID}{}
\newcommand{\confName}{}
\newcommand{\confYear}{}
\AtBeginDocument{\crefsetup}
\newcommand{\firstword}[2]{#1#2}
\newcommand{\figwidth}{0.95\linewidth}
\newcommand{\overviewwidth}{\textwidth}
\title{\papertitle}
\author{Fu Dai}
\begin{document}
\maketitle
\begin{abstract}
Face recognition training corpora typically contain many images per identity, whereas operational enrollment often provides a single photograph. Consequently, single-image identities only provide different-identity pairs and the utility of such datasets for verification is not obvious, especially when evaluated at very low false match rates.

The paper is composed of two parts: (1) we present a training procedure for classification-based learning on single-photo identities, which treats each identity as a class and initializes its classifier weight vector with the pretrained embedding of its single photo; (2) we propose an auxiliary loss, QGap, added to a margin-based softmax objective, which compares the current minibatch with a memory of embeddings from recent minibatches. The loss decreases the mean of the highest different-identity similarities at two target operating points, while increasing the mean of the lowest similarities between image embeddings and the weight vectors of their own classes.

On public datasets, we show that the addition of 200,000 single-photo identities to a multi-image dataset for training reduces the same-identity rejection rate at a false match rate of $10^{-6}$ from $11.11\%$ to $10.65\%$ using the softmax objective alone, and to $9.67\%$ using the QGap loss. With duplicate training labels merged, QGap outperforms a tuned method that uses the same embedding memory at false match rates from $10^{-4}$ to $10^{-7}$ on two held-out identity sets, by $0.29$ points at $10^{-6}$ and $0.17$ at $10^{-7}$. This holds for fine-tuned ResNet models, and across further settings neither method is consistently better at $10^{-7}$.

\end{abstract}
  \section{Introduction}
\label{sec:intro}

\newcommand{\motivfig}{\centering
\ifdim\linewidth<4in\def\motivw{\linewidth}\else\def\motivw{0.55\linewidth}\fi
\includegraphics[width=\motivw]{fig/motivation/motivation_col.pdf}
\caption{Motivation. (a)~A single-photo corpus contains no matching pair (synthetic faces). (b)~Scores of the base model on our test set: at $\mathrm{FMR}=10^{-6}$ the threshold falls where the impostor and genuine tails overlap, so low-FMR errors are decided by the two tails.}
\label{fig:motivation}}
\makeatletter
\if@twocolumn
  \suppressfloats[t]
  \begin{figure}[t]\motivfig\end{figure}
\else
  \begin{figure}[!htb]\motivfig\end{figure}
\fi
\makeatother

\firstword{A}{face} corpus with one photograph per person is a common product of enrollment: a registry or an access-control system stores one canonical image of each person, often for millions of people. Public training sets have the opposite shape. MS1MV3~\cite{deng2019lightweight} averages about $55$ images per identity and WebFace42M~\cite{zhu2021webface260m} about $21$. The standard way to train on them is a margin-based softmax such as CosFace~\cite{wang2018cosface} or ArcFace~\cite{deng2019arcface}, a classifier over identities that relies on each class supplying several views from which variation within a person can be learnt.

Whether a single-photo corpus can help such a model depends on how the model is judged. A deployed verification system compares two images and accepts the pair when their similarity reaches a decision threshold. The false match rate (FMR) is the share of different-person (impostor) pairs that reach the threshold, and the false non-match rate (FNMR) is the share of same-person (genuine) pairs that fall below it. A system fixes the threshold that gives a target FMR, typically one in $10^{5}$ or $10^{6}$, and its accuracy is the FNMR at that threshold; lower is better. A single-photo corpus contains millions of impostor pairs and not one genuine pair, so it carries information about one side of this trade-off only (\cref{fig:motivation}a). At a low FMR the trade-off is decided in the tails: the threshold sits where the highest impostor scores meet the lowest genuine scores (\cref{fig:motivation}b), so a model improves there only by lowering the first or raising the second.

Existing work leaves two problems open for this kind of data. The first problem is the data itself. Methods for long-tailed face data target identities with few images, which usually means several~\cite{zhang2017range,yin2019feature,zhong2019unequal}; studies of training with few images per identity start at two images~\cite{du2020sst,zhu2019bisample}; and the one-shot identities of the MS-Celeb-1M low-shot setting are judged by closed-set identification~\cite{guo2017oneshot}. We found no study of what happens to FNMR at a low FMR when a strong pretrained model is trained further on identities that have exactly one photograph, nor of how such identities should enter the training. The obvious recipe adds every single-photo identity as one more class and trains with the margin softmax unchanged. We call this recipe naive training, or Naive for short. It is the reference throughout the paper.

The second problem is the objective. A margin softmax compares each sample with its own negative classes, and nothing in it names the FMR at which the system will run. Objectives that name an operating point exist in learning theory, for instance the miss rate at a bounded false-alarm rate~\cite{scott2005np,kumar2021implicit}, but they are formulated for labelled examples of two classes, not for pairs of images scored by the network being trained. In face recognition such objectives either add a penalty for fairness~\cite{xu2021cifp}, or build same-person and different-person pairs between the batch and a memory of stored features and count, through a sigmoid, the pairs on the wrong side of one threshold~\cite{liu2022anchorface}. Such a loss acts at one operating point, whereas a deployed system is assessed over a range of them. Its genuine pairs also need a stored feature of another image of the person, and a single-photo identity has no second photograph. An objective for single-photo data should therefore cover a stated range of FMR and should give every image a genuine score without a second photograph.

We examine both problems on public data before proposing a method. The base model is the public ResNet-100 trained on MS1MV3, and the single-photo identities are WebFace42M identities screened against its training set. When the base model is fine-tuned on $20{,}000$ such identities with naive training, FNMR at $\mathrm{FMR}=10^{-6}$ rises by about half a point, whereas the same identities with eight photographs each lower it. For the second problem, we compute where a softmax with the usual scale of $64$ places its weight over the impostor scores of the base model. Most of the weight falls on impostors whose FMR lies in a hundredfold range around $1/N$, where $N$ is the number of negative classes. The operating point of the softmax is thus a by-product of the class count and not a choice.

\begin{figure*}[t]
\centering
\resizebox{\overviewwidth}{!}{\input{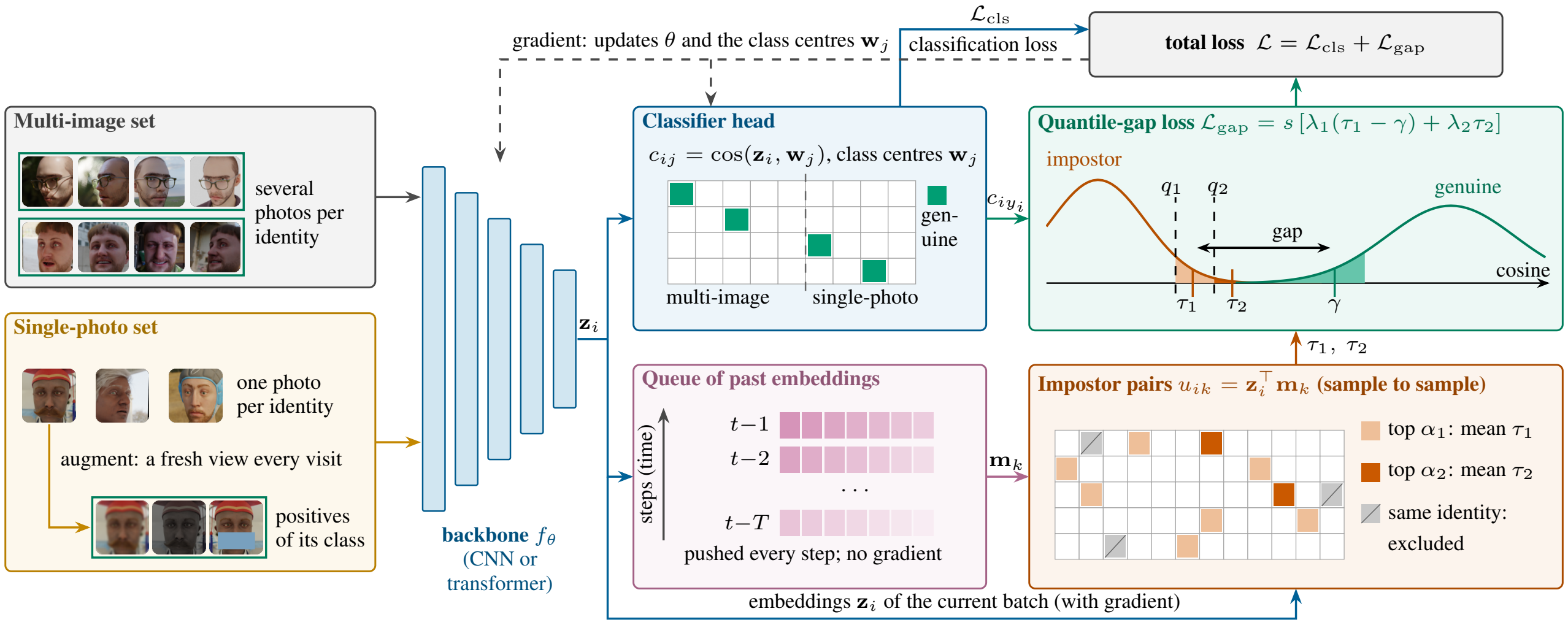}}
\caption{Overview of one training step. A multi-image set and a single-photo set enter one backbone, and a fresh augmented view of each single photograph serves as a positive of its class. The classifier head holds one class centre $\vw_j$ for each identity and gives the classification loss $\Lcls$ and the genuine cosines $c_{iy_i}$. A queue holds the embeddings of the last $T$ steps without gradient. The batch is paired with the queue, pairs of the same identity are excluded, and the remaining scores $u_{ik}$ are impostor scores between two samples. Their top fractions $\alpha_1$ and $\alpha_2<\alpha_1$ have means $\tau_1$ and $\tau_2$, and $\gamma$ is the mean of the lowest fraction $\varphi$ of genuine cosines. The quantile-gap loss $\Lgap$ widens the gap between $\gamma$ and $\tau_1$ and lowers $\tau_2$. Thumbnails are synthetic (DigiFace-1M~\cite{bae2023digiface}) and depict no real person.}
\label{fig:overview}
\end{figure*}

Based on these two observations, we propose a way to train on single-photo identities and a loss, QGap, that is tied to stated FMR levels (\cref{fig:overview}). The training recipe rests on the classifier head, the last layer of the network, which holds one weight vector per training identity; we call this vector the class centre. A single-photo identity gets a class centre like any other identity, started from the base model's embedding of its photograph, and augmented views of the photograph are scored against that centre. The centre gives the identity a genuine score at every visit. QGap is added to the margin softmax. Its impostor scores are cosines between the embeddings of the current batch and a queue of embeddings from recent steps, which is the type of score on which FMR is defined. From these scores QGap takes the mean of the highest fraction $\alpha_1$ and the mean of the highest fraction $\alpha_2$, where $\alpha_2<\alpha_1$ and both fractions are expressed in units of FMR. QGap subtracts the mean of the lowest genuine scores of the batch from the first mean and then minimises the result.

We evaluate on $100{,}000$ further WebFace42M identities screened against the training set of the base model. Each of those identities has four images, and we score all pairs. Hyper-parameters are selected on $50{,}000$ separate validation identities, and a second held-out pool of $100{,}000$ identities, which took part in no hyper-parameter selection, repeats the test. We also evaluate on IJB-C and IJB-B~\cite{maze2018ijbc,whitelam2017ijbb}. The threshold at $\mathrm{FMR}=10^{-7}$ is set by about $8{,}000$ impostor pairs, so labels that belong to one person are merged in the training set before training (\cref{sec:setup}). In mixed training on MS1MV3 plus $200{,}000$ single-photo identities, naive training already reduces FNMR at $\mathrm{FMR}=10^{-6}$ by $0.51$ points compared with MS1MV3 alone, and QGap reduces it by a further $0.98$ points. Compared with a re-implementation of the queue-based method AnchorFace~\cite{liu2022anchorface} that we tuned in the same way, QGap is better by $0.29$ points at this operating point and by $0.17$ points at $\mathrm{FMR}=10^{-7}$ over three training seeds, and the second pool gives $0.29$ and $0.18$ points. Our contributions are:

\begin{itemize}\itemsep0pt
\item A study of training on single-photo identities and a recipe that follows from it. Used alone with the margin softmax, single-photo identities raise FNMR at low FMR; as classes with imprinted centres and augmented positives, mixed into a multi-image set, they lower it with a ResNet-100 base model (\cref{sec:single,sec:main}).
\item QGap, a quantile-gap loss that takes tail means of sample-to-sample impostor scores at two stated FMR levels and the mean of the lowest genuine scores from the classifier head, so that it applies to identities with one photograph (\cref{sec:pool,sec:loss,sec:risk}).
\end{itemize}
\ifcompact\ifjournal\section{Related Work}
\label{sec:related}

\textbf{Margin softmax and shared thresholds.} CosFace~\cite{wang2018cosface} and ArcFace~\cite{deng2019arcface} add a margin to the target logit of a cosine softmax, AdaFace~\cite{kim2022adaface} makes the margin depend on the feature norm, and Partial FC~\cite{an2022partialfc} scales these losses to millions of classes. Each sample is compared with its own negative classes, so no threshold is shared across samples. Xu et al.~\cite{xu2021cifp} penalise the false positive rate of each instance at a threshold read from one batch, for fairness. Liu et al.~\cite{liu2022oneface} estimate one threshold from a queue of features to align domains, and Zhou et al.~\cite{zhou2023uniface} and Zhang et al.~\cite{zhang2024tcm} train for a consistent threshold. These works show that a shared threshold can be estimated during training, but they do not minimise the false non-match rate (FNMR) at a stated low false match rate (FMR).

\textbf{Objectives at a target FMR.} Neyman--Pearson classification minimises the miss rate under a bound on the false-alarm rate~\cite{scott2005np}, and later work optimises accuracy at the top quantile of scores~\cite{boyd2012top} or treats the threshold of a rate constraint as an implicit function of the parameters~\cite{kumar2021implicit}. These methods are formulated for labelled examples of two classes, not for pairs scored by the network being trained. In face recognition the closest objective is AnchorFace by Liu et al.~\cite{liu2022anchorface}. It keeps a memory of recent features, forms sample-to-sample pairs between the batch and this memory, reads an anchor threshold from the impostor pairs and replaces the indicator functions of the accept rates with sigmoids around it. QGap takes the same impostor pairs. It differs in three ways. Its impostor term is the mean of the scores above a level, a convex upper bound of the threshold that needs no temperature (\cref{sec:risk}); it combines two FMR levels instead of one anchor; and its genuine term is the mean of the lowest sample-to-centre cosines, which every sample has, whereas the genuine pairs of AnchorFace match a sample with stored features of its identity, and for a single-photo identity these can only be augmented views of the same photograph.

\textbf{Partial AUC and tail means.} The mean of a distribution beyond a quantile, the conditional value at risk (CVaR), bounds that quantile from above and can be minimised in convex form~\cite{rockafellar2000cvar}. Bai et al.~\cite{bai2020pauc} optimise the partial AUC for speaker verification with a hinge on the top $10^{-3}$ to $10^{-2}$ of the negatives in a batch, Zhu et al.~\cite{zhu2022sopa} show that the mean loss over the highest negatives estimates the one-way partial AUC, Yang et al.~\cite{yang2022twoway} optimise the two-way partial AUC, which also restricts the positives to their lowest scores, and Yao et al.~\cite{yao2022rangepauc} optimise the partial AUC over a range of rates. One batch holds too few negatives to reach $10^{-5}$ or below, and a hinge gives no gradient once a pretrained model separates the pair by the margin. QGap belongs to this family. It uses tail means with a linear gap at levels two to three orders of magnitude deeper than Bai et al., and a queue makes these depths estimable.

\textbf{Long-tailed data and single samples per person.} Weight imprinting~\cite{qi2018imprint} sets a new class weight from the embedding of its samples, and DocFace~\cite{shi2019docface} applies a dynamic variant of it to ID-document photographs matched with selfies. We found no study of how identities with exactly one photograph should enter the fine-tuning of a strong pretrained model judged by FNMR at FMR from $10^{-4}$ to $10^{-7}$.
\fi\else
\fi\section{Method}
\label{sec:method}

\subsection{Setting and notation}
\label{sec:setting}

Let $f_\theta$ be the backbone and let the classifier head hold one weight
vector $\vw_j$, the class centre, for each of $N$ training identities. A step
processes a batch of $B$ images $x_i$ with labels $y_i$. We write
$\vz_i=f_\theta(x_i)/\lVert f_\theta(x_i)\rVert$ for the embedding of image
$i$, normalised to unit length. The head computes the cosine matrix
\begin{equation}
c_{ij}=\frac{\vz_i^{\top}\vw_j}{\lVert\vw_j\rVert},
\qquad i=1,\dots,B,\quad j=1,\dots,N .
\label{eq:cos}
\end{equation}
We call $c_{i y_i}$ the genuine cosine of sample $i$. Margin-based softmax
losses are computed from this matrix and differ only in how they modify the
genuine cosine. With $\theta_{ij}=\arccos c_{ij}$, they share the form
\begin{equation}
\begin{aligned}
\Lcls&=-\frac{1}{B}\sum_{i=1}^{B}\log
\frac{e^{s\,\psi_i}}{e^{s\,\psi_i}+\sum_{j\neq y_i}e^{s\,c_{ij}}},\\
\psi_i&=\cos\!\big(\theta_{iy_i}+a_i\big)-b_i ,
\end{aligned}
\label{eq:cls}
\end{equation}
where $s$ is the scale, $a_i$ an angular margin and $b_i$ an additive margin.
CosFace~\cite{wang2018cosface} sets $a_i=0$ and $b_i=m$ for a constant $m$, and
ArcFace~\cite{deng2019arcface} sets $a_i=m$ and $b_i=0$.
AdaFace~\cite{kim2022adaface} makes both margins depend on the norm of the
embedding. We refer to \cref{eq:cls} with any
of these margins as the classification loss. QGap does not depend on the choice
of margin, because it uses embeddings and cosines before any margin is applied.

Whatever the margin, \cref{eq:cls} compares each sample only with the class
centres of its own row. An FMR, in contrast, is defined by one threshold over
all pairs of images. An objective tied to an FMR therefore needs a large set of
impostor scores that share a threshold, and the next subsection builds it.

\subsection{Impostor scores from a queue of embeddings}
\label{sec:pool}

At test time a score is the cosine between the embeddings of two images. QGap
uses scores of the same kind during training. It keeps a first-in-first-out
queue that holds the embeddings of the last $T$ steps together with their
labels. Let $\mathbf{m}_k$ and $y'_k$, for $k=1,\dots,BT$, be the embeddings and
labels in the queue at the start of a step. The step computes the pair scores
\begin{equation}
u_{ik}=\vz_i^{\top}\mathbf{m}_k ,\qquad i=1,\dots,B,\quad k=1,\dots,BT ,
\label{eq:pairs}
\end{equation}
and keeps the impostor pairs
$\mathcal{P}=\{(i,k): y_i\neq y'_k\}$, whose number we denote by $n$. Pairs of
the same identity are excluded and play no part in the loss. After the loss has
been computed, the embeddings of the batch are appended to the queue and the
oldest step is dropped. Queue entries are stored without gradient, so the
gradient of a pair score reaches the backbone through $\vz_i$ only.

The queue is there to make low FMR levels reachable. A level $\alpha$ is
estimated from the $\alpha n$ highest of the $n$ impostor scores. For example, a
batch of $500$ images paired with itself gives about $2.5\times10^{5}$ ordered
pairs, of which two or three lie above the threshold at $\alpha=10^{-5}$. With a
queue of $1{,}000$ steps the same batch gives $2.5\times10^{8}$ pairs and
$2{,}500$ above that threshold. The price is the storage of $BT$ embeddings and
one matrix product of size $B\times BT$ per step. A further cost is that queued
embeddings were produced by earlier parameters. They serve as fixed reference
points for the current batch, and the queue length bounds how old they can be.

\subsection{The quantile-gap loss}
\label{sec:loss}

The loss is built from tail means of the impostor pair scores at $K$ levels and
one tail mean of the genuine cosines. Let $\alpha_1>\alpha_2>\dots>\alpha_K$ be FMR levels. For level $l$, let
$k_l=\lceil\alpha_l n\rceil$, let the threshold $q_l$ be the $k_l$-th largest
score among the impostor pairs $\mathcal{P}$ of the step, and let
$\mathcal{I}_l=\{(i,k)\in\mathcal{P}: u_{ik}\ge q_l\}$ be the pairs at or above
it. The impostor tail mean of level $l$ is
\begin{equation}
\tau_l=\frac{1}{|\mathcal{I}_l|}\sum_{(i,k)\in\mathcal{I}_l}u_{ik} .
\label{eq:tau}
\end{equation}
The thresholds are exact order statistics of the current step's pairs, and the
tails are nested, $\mathcal{I}_K\subset\dots\subset\mathcal{I}_1$. On the genuine
side, let $\mathcal{G}$ be the $\lceil\varphi B\rceil$ samples with the lowest
genuine cosine in the batch, and
\begin{equation}
\gamma=\frac{1}{|\mathcal{G}|}\sum_{i\in\mathcal{G}}c_{iy_i}
\label{eq:gamma}
\end{equation}
their mean. The quantile-gap loss and the training objective are
\begin{equation}
\Lgap=s\Big[\lambda_1(\tau_1-\gamma)+\sum_{l=2}^{K}\lambda_l\,\tau_l\Big],
\qquad \mathcal{L}=\Lcls+\Lgap ,
\label{eq:gap}
\end{equation}
with the scale $s$ of \cref{eq:cls} and non-negative weights $\lambda_l$. Which
pairs belong to the tails and which samples to $\mathcal{G}$ is decided without
gradient; the gradient flows through the selected scores. The method we call
QGap is the instance $K=2$,
\begin{equation}
\Lgap=s\,\big[\lambda_1(\tau_1-\gamma)+\lambda_2\,\tau_2\big] ,
\label{eq:gap2}
\end{equation}
and QGap-1L is the instance $K=1$, in which the second term is absent.

The parts of \cref{eq:gap} have the following reasons.
\textbf{Genuine side from the head.} The genuine side of the surrogate is given by the cosine of a sample with its own class centre, rather than with a second sample. A single-photo identity has no second photograph with which to form a genuine pair, whereas its class centre yields a genuine cosine at every visit (\cref{sec:single}). The same holds for a multi-image identity that happens to have no other image in the queue.

\textbf{Two sides.} The first level of the surrogate is a gap between two tails. A term on the impostor tail alone can be lowered by lowering all scores, genuine ones included, and a term on the genuine tail alone does not act at the target FMR.

\textbf{A linear gap.} The usual surrogate in the partial-AUC literature is a hinge function, which is zero once a genuine score clears the threshold by a margin. On the training identities of a pretrained model almost every genuine cosine already does, so a hinge has almost no gradient to give; our first version had this form and stayed inactive for this reason. A linear gap keeps both tails under pressure however far apart they are, and $\lambda_1$ sets the size of that pressure relative to the classification loss.

\textbf{Deeper levels without a genuine term.} The levels $l\ge2$ add weight to the highest impostor pairs and nothing else. The genuine tail is already pulled up by the first level, and its weight $\lambda_1$ is kept as a separate setting.

\ifcompact\else\begin{algorithm}[t]
\caption{Training with QGap ($K$ levels; QGap uses $K=2$).}
\label{alg:step}
\begin{algorithmic}[1]
\Require pretrained backbone $f_\theta$; multi-image set and single-photo set
         with $N$ identities in total; levels $\alpha_1>\dots>\alpha_K$ with
         weights $\lambda_1,\dots,\lambda_K$; genuine fraction $\varphi$; queue
         length $T$ (steps); warm-up $W$ (steps); scale $s$ and margins of
         $\Lcls$
\Ensure fine-tuned $\theta$
\Statex \textbf{Initialisation}
\State $\vw_j\gets$ normalised mean of the embeddings of the images of identity
       $j$ \Comment{imprint; one image for a single-photo identity}
\State queue $\mathcal{Q}\gets$ empty, at most $T$ entries
\Statex \textbf{For each step} $t=1,2,\dots$
\State draw a batch $\{(x_i,y_i)\}_{i=1}^{B}$ from the union of the two sets;
       replace each single photograph by a fresh augmented view
\State $\vz_i\gets f_\theta(x_i)/\lVert f_\theta(x_i)\rVert$;\quad
       $c_{ij}\gets\vz_i^{\top}\vw_j/\lVert\vw_j\rVert$ for all $i,j$
       \Comment{\cref{eq:cos}}
\State $\Lcls\gets$ classification loss on $c$ \Comment{\cref{eq:cls}}
\If{$t\le W$ or $\mathcal{Q}$ is empty}
  \State $\Lgap\gets0$
\Else
  \State $\{(\mathbf{m}_k,y'_k)\}\gets$ all embeddings and labels in $\mathcal{Q}$
  \State $u_{ik}\gets\vz_i^{\top}\mathbf{m}_k$ for all $i,k$ \Comment{\cref{eq:pairs}}
  \State $\mathcal{P}\gets\{(i,k):y_i\ne y'_k\}$;\quad $n\gets|\mathcal{P}|$
  \For{$l=1,\dots,K$} \Comment{selection without gradient}
    \State $k_l\gets\lceil\alpha_l n\rceil$;\quad $q_l\gets$ the $k_l$-th
           largest of $\{u_{ik}:(i,k)\in\mathcal{P}\}$
    \State $\mathcal{I}_l\gets\{(i,k)\in\mathcal{P}:u_{ik}\ge q_l\}$;\quad
           $\tau_l\gets$ mean of $u_{ik}$ over $\mathcal{I}_l$ \Comment{\cref{eq:tau}}
  \EndFor
  \State $\mathcal{G}\gets$ the $\lceil\varphi B\rceil$ samples with the lowest
         $c_{iy_i}$;\quad $\gamma\gets$ their mean \Comment{\cref{eq:gamma}}
  \State $\Lgap\gets s\,[\lambda_1(\tau_1-\gamma)+\sum_{l\ge2}\lambda_l\tau_l]$
         \Comment{\cref{eq:gap}}
\EndIf
\State update $\theta$ and all $\vw_j$ with $\nabla(\Lcls+\Lgap)$; the gradient of
       $\Lgap$ reaches $\vz_i$ through the pairs in $\mathcal{I}_1$ and
       $\vz_i,\vw_{y_i}$ through the samples in $\mathcal{G}$
\State append $\{(\vz_i,y_i)\}_{i=1}^{B}$ to $\mathcal{Q}$ without gradient; if
       $\mathcal{Q}$ holds more than $T$ steps, drop the oldest
\end{algorithmic}
\end{algorithm}
\fi

\subsection{Tail means as risk measures}
\label{sec:risk}

The form of \cref{eq:gap} follows from two standard results on tail means, which
we state here together with what they do not provide.

\textbf{One level targets one operating point.} The mean of the highest
fraction $\alpha$ of a set of scores is known as their conditional value at
risk (CVaR) at level $\alpha$~\cite{rockafellar2000cvar}. Two of its properties
matter here. It is never smaller than the threshold above which it is taken,
\begin{equation}
\tau_l\;\ge\;q_l ,
\label{eq:bound}
\end{equation}
and it is a convex function of the scores, whereas the threshold itself is not.
The threshold $q_1$ is the decision threshold at $\mathrm{FMR}=\alpha_1$ on the
impostor pairs of the step, and the FNMR at that FMR is the share of genuine
scores below it. Lowering $\tau_1$ thus lowers an upper bound on the threshold,
and raising $\gamma$ raises the genuine scores that are closest to it. The gap
$\tau_1-\gamma$ is in this sense a surrogate for the FNMR at one operating
point. It is not a bound on the FNMR.

\ifcompact The deepest usable level is limited by the number of impostor pairs per step, and the levels and weights are chosen empirically.\else\textbf{The limit on depth.} Level $l$ is estimated from $k_l=\alpha_l n$
pairs per step, and each of them carries the gradient weight $s\lambda_l/k_l$.
As the level deepens, fewer pairs determine $\tau_l$, its variance from step to
step grows, and each pair is moved harder. The deepest usable level therefore
depends on the number of impostor pairs per step, that is, on the batch size
and the queue length. The paragraph on the depth of the second level below
reports where this limit lies in our setting.

\textbf{What is not derived.} These results give the form of the loss and not
its settings. The levels $\alpha_l$, the weights $\lambda_l$ and the fraction
$\varphi$ were chosen empirically (\cref{sec:setup,sec:ablation}).
\fi

\subsection{Training on single-photo identities}
\label{sec:single}
A single-photo identity is treated as a class like any other class. Three provisions make this approach work. First, the class centre is initialised from the pretrained model's embedding of the photograph, normalised to unit length. This is called weight imprinting~\cite{qi2018imprint,shi2019docface}. A randomly initialised row that is visited only a few times cannot reach a useful position, so this initialisation is important; without it, fine-tuning fails.

Second, every time the single photograph is drawn, a fresh augmented view of it is produced. The genuine cosine of a single-photo sample is then the cosine between this augmented view and the centre of its own class. The model therefore sees a new version of the photograph at every visit.

Third, the single-photo identities are mixed into a multi-image set, so that every batch includes both types of identities. The multi-image identities provide variation within a person that is real and not synthetic.

With these three provisions in place, single-photo identities appear on both sides of \cref{eq:gap}. Their embeddings go into the queue and form impostor pairs with all other identities. This adds identities to the impostor tail that the multi-image set alone would not contain. Their augmented views are candidates for $\mathcal{G}$, and the genuine side of the loss acts on them whenever they rank among the lowest genuine cosines in the batch.

The same three provisions without $\Lgap$ define the reference condition of our experiments. We call this setup Naive. In Naive, single-photo identities are added as classes with imprinted centres and augmented views, and the model is trained with the classification loss of \cref{eq:cls} alone. Naive and QGap thus differ only in the loss.

\ifcompact\else\subsection{Variants and relation to AnchorFace}
\label{sec:relation}

\textbf{QGap-Centre.} The ablation QGap-Centre is our first version of the
loss, with one level and impostor scores taken from the head instead of the
queue; \cref{app:relation} describes it.

\textbf{AnchorFace.} AnchorFace~\cite{liu2022anchorface} also pairs the batch
with stored embeddings of earlier steps and takes a threshold as a quantile of
the impostor pairs. QGap shares this construction and differs in three
respects. The impostor term is a tail mean above the threshold and not a
sigmoid count around it, which removes the temperature and gives the term the
properties of \cref{sec:risk}. Several levels can be combined. And the genuine
term is the lowest fraction of sample-to-centre cosines, which exists for an
identity with a single photograph, whereas AnchorFace takes its genuine scores
from sample pairs. \cref{app:relation} also relates one level of the loss to
the two-way partial AUC~\cite{yang2022twoway}.
\fi

  \section{Experiments}
\label{sec:experiments}

\ifcompact
\else
The experiments address six questions. (i) When training uses only single
photographs, how much performance is lost, and at which false match rates does
a classification loss exert the strongest pressure (\cref{sec:diag})? (ii) What
does QGap contribute beyond the classification loss alone (\cref{sec:main})?
(iii) Which components of QGap account for the improvement
(\cref{sec:ablation})? (iv) How does QGap compare with a tuned objective that
targets a specific operating point, and with other objectives that weight hard
pairs (\cref{sec:baselines,sec:more})? (v) Does the gain depend on the
identities having one photograph, or on their source
(\cref{sec:multi})? (vi) Do the trends
persist across other settings, seeds, 1:N identification and training from
scratch, and what is the
computational cost (\cref{sec:general})? (vii) Does the comparison hold on
fresh identities that were scored only once, after every choice had been made
(\cref{sec:fresh})? We begin by describing the data, experimental conditions,
and evaluation protocol.
\fi

\subsection{Setup}
\label{sec:setup}

\textbf{Base model.} All runs start from the publicly released ResNet-100 model
trained with ArcFace on MS1MV3~\cite{deng2019arcface,deng2019lightweight}, which
contains $93{,}431$ identities. We refer to this checkpoint as \emph{Base} when
it is evaluated without additional fine-tuning.

\textbf{Held-out identities.} Both the single-photo training identities and the
test identities are screened against the training set of Base. We sample them from
WebFace42M~\cite{zhu2021webface260m}, restricting to a pool of approximately
$1.15$ million identities that (i) are not flagged by an overlap audit against
MS1MV3 and (ii) have more than eight images. All identity sets
used below are drawn from this pool and are disjoint by identity label, with
one exception: the $900{,}000$ single-photo identities
include the fresh pool defined below, so those runs are scored on the main
test set only. A \emph{single-photo identity} is formed by retaining one image and
discarding the remaining images.

\textbf{Test sets.} A further $150{,}000$ held-out identities with four images
each are split by a hash of their label into a \emph{validation set} of
$50{,}000$ identities, used only to select hyper-parameters, and a \emph{main
test set} of $100{,}000$ identities. We score all pairs among the $400{,}000$
images of the main test set, resulting in $8.0\times10^{10}$ impostor pairs
and $600{,}000$ genuine pairs. For a target false match rate (FMR), the
decision threshold is set on the impostor pairs of the model under test; the
false non-match rate (FNMR) is the fraction of genuine pairs falling below this
threshold. We report FNMR (\%) for
$\mathrm{FMR}\in\{10^{-4},\dots,10^{-7}\}$ and treat $10^{-6}$ as the primary
operating point. At $10^{-7}$ the threshold is determined by approximately
$8{,}000$ impostor pairs, and we therefore do not report lower operating
points. A second held-out pool of $100{,}000$ further identities with four
images each, which took part in no hyper-parameter selection, is scored in the
same way; we call it the \emph{fresh pool}.

\ifjournal
Two additional test sets do not share the source of the single photographs. IJB-C~\cite{maze2018ijbc} and IJB-B~\cite{whitelam2017ijbb} are evaluated using the 1:1 template protocol; at $\mathrm{FMR}=10^{-5}$ their thresholds are determined by only about $156$ and $80$ impostor pairs, so we rank methods on them at $10^{-4}$ and $10^{-5}$ only (supplement).
\else
Two additional test sets do not share the source of the single photographs,
and both are much smaller than the main test set. IJB-C~\cite{maze2018ijbc} is
evaluated using the 1:1 template protocol, which has $15{,}638{,}932$ impostor
and $19{,}557$ genuine template pairs from $3{,}531$ subjects. At
$\mathrm{FMR}=10^{-5}$ its threshold is therefore determined by about $156$
impostor pairs, against $800{,}000$ on the main test set, and at $10^{-6}$ by
about $16$, so results at $10^{-6}$ are indicative only. One genuine pair moves
FNMR by $0.005$ points. IJB-B~\cite{whitelam2017ijbb} has $8{,}000{,}000$
impostor and $10{,}270$ genuine template pairs from $1{,}845$ subjects under the
same protocol; we report it at $10^{-4}$ and $10^{-5}$, where its threshold
rests on about $800$ and $80$ impostor pairs. IJB results come from one seed
and have no intervals.

\fi

\textbf{Duplicate labels.} One person can hold two labels in the training
set. We merge such duplicate labels before training, and all methods are trained
on the same cleaned labels. The validation and test identities are not changed.
The main comparison (\cref{sec:main}) uses the cleaned labels. The ablations and
the further settings use the original labels, which their tables state.

\textbf{Training settings.} In the \emph{single-photo-only} setting, Base is
fine-tuned on $20{,}000$ single-photo identities (and no additional data) for
$26$ steps. In \emph{mixed training}---the default unless stated otherwise---Base
is fine-tuned on MS1MV3 jointly with $S$ single-photo identities (default
$S=200{,}000$). All runs use a CosFace classification loss and a single GPU; the
remaining training settings are not reported.

\textbf{Conditions.} Conditions differ in the additional loss term applied
alongside the classification loss. \emph{MS-only} uses MS1MV3 only, with the
classification loss. \emph{Naive} adds single-photo identities as additional
classes and still uses only the classification loss (\cref{sec:single}); it is
the primary reference condition. \emph{QGap} denotes our method
(\cref{eq:gap2}). \emph{AnchorFace}~\cite{liu2022anchorface}
is a published objective with a threshold shared across samples; it is our
re-implementation. AnchorFace is reported both
with its default settings and after tuning (tuned). Unless stated otherwise,
QGap uses $\alpha_1=10^{-5}$, $\lambda_1=0.5$, $\alpha_2=10^{-6}$,
$\lambda_2=0.25$, $\varphi=0.2$, and a queue length of $1{,}000$ steps.

\textbf{Selection of hyper-parameters.} Hyper-parameters for QGap-1L, QGap, and
AnchorFace are selected on the validation set. The names ``(tuned)'' and
``QGap'' below refer to the settings selected in this way. The search and the
selected values beyond the defaults stated above are not reported.

\ifjournal\else
\fi

\ifcompact \textbf{Intervals and seeds.} The main comparison has three seeds per method, and its $95\%$ intervals come from a paired bootstrap that resamples test identities and training seeds together; its bootstrap $p$-values are corrected with the Holm procedure~\cite{holm1979simple}. All other intervals are $95\%$ identity-level paired bootstrap intervals of one seed; four further settings have three seeds: $S=20{,}000$, ResNet-50 and ResNet-34, and $S=900{,}000$.\else\textbf{Intervals and seeds.} For the main test set we report $95\%$ intervals
from an identity-level paired bootstrap with $1{,}000$ replicates, in which
each model's threshold is re-estimated from its own impostor tail. The
intervals describe the sampling of test identities and not the variation
between training runs, which we report through seeds. Naive, QGap, QGap-1L,
QGap-Centre and AnchorFace have three seeds in mixed training with
$S=200{,}000$; Naive, QGap and AnchorFace (tuned) also have three seeds in the
three settings of \cref{tab:seeds} and with $S=900{,}000$
(\cref{tab:gencontrast}), and all other runs have one. For the first
four settings, \cref{sec:fresh,app:r4} also give intervals from a hierarchical
bootstrap that resamples the identities and the three seeds together, so that
they include the variation between training runs. The main comparison
(\cref{tab:cleanmain}) uses the same hierarchical bootstrap on the original
and on the cleaned labels.
\fi

\ifcompact\else\subsection{Diagnosis: single photographs and the softmax}
\label{sec:diag}

Two experiments motivate the method, and \cref{app:diag} reports them in full.

\textbf{What single photographs cost.} We fine-tune Base on the same
$20{,}000$ held-out identities with $k$ images each, for $k$ of $1$, $2$, $4$
and $8$, using the classification loss only. With one image per identity, FNMR
at $\mathrm{FMR}=10^{-6}$ rises by $0.51$ points on a diagnostic test set, and
the interval excludes zero. With eight images it falls by $0.84$ points
(\cref{tab:k}). On the main test set the same single-photo-only fine-tuning
gives $11.59\%$ against $11.10\%$ for Base, and adding the earlier variant
QGap-Centre brings it back to $11.01\%$ (\cref{tab:single}). Fine-tuning on
single photographs alone therefore makes the model worse under the
classification loss, and a quantile-gap loss removes that cost.

\textbf{Where a softmax applies its pressure.} In \cref{eq:cls} a negative
with cosine $c$ receives gradient in proportion to $e^{sc}$. We draw $N$
negatives for one sample from the impostor scores of Base and record how this
weight is distributed over FMR. For $N=10^{5}$ and $s=64$, $80\%$ of the weight
lies between FMR $10^{-4}$ and $10^{-6}$, and the peak moves by a factor of ten
in FMR whenever $N$ grows tenfold (\cref{fig:tilt}). A softmax over $N$ classes
therefore places most of its weight within a factor of ten of the FMR $1/N$ per sample at both scales that we tested. QGap
instead takes its levels as inputs and its thresholds from all impostor pairs
of a step.
\fi

\subsection{Main results}
\label{sec:main}

\begin{table*}[t]
\centering\footnotesize
\setlength{\tabcolsep}{4pt}
\caption{Mixed training with $200{,}000$ single-photo identities, three seeds
per method. We report FNMR (\%) as mean $\pm$ standard deviation over the seeds
on the main test set ($100{,}000$ held-out WebFace42M identities) and on the
fresh pool ($100{,}000$ further identities that took part in no
hyper-parameter selection), each with $8.0\times10^{10}$ impostor pairs. Paired differences are in points
between means over the seeds, with $95\%$ intervals from a bootstrap that
resamples identities and seeds; negative values favour QGap. Bold indicates the
lowest value in each column; Base was not evaluated on the fresh
pool.}
\label{tab:cleanmain}
\adjustbox{max width=\textwidth}{\begin{tabular}{@{}lcccccccc@{}}
\toprule
 & \multicolumn{4}{c}{main test set, at FMR} & \multicolumn{4}{c}{fresh pool, at FMR} \\
\cmidrule(lr){2-5}\cmidrule(l){6-9}
method or contrast & $10^{-4}$ & $10^{-5}$ & $10^{-6}$ & $10^{-7}$ & $10^{-4}$ & $10^{-5}$ & $10^{-6}$ & $10^{-7}$ \\
\midrule
\multicolumn{9}{@{}l}{\emph{FNMR (\%), cleaned training labels (main comparison), mean $\pm$ standard deviation over three seeds}} \\
Base (no fine-tuning) & 3.14 & 6.29 & 11.10 & 17.59 & \multicolumn{4}{c}{---} \\
Naive & 3.19{\scriptsize$\pm$0.01} & 6.17{\scriptsize$\pm$0.02} & 10.65{\scriptsize$\pm$0.04} & 16.56{\scriptsize$\pm$0.04} & 3.20{\scriptsize$\pm$0.01} & 6.27{\scriptsize$\pm$0.01} & 10.80{\scriptsize$\pm$0.03} & 16.67{\scriptsize$\pm$0.02} \\
AnchorFace (tuned) & 3.20{\scriptsize$\pm$0.01} & 5.92{\scriptsize$\pm$0.01} & 9.96{\scriptsize$\pm$0.01} & 15.39{\scriptsize$\pm$0.02} & 3.23{\scriptsize$\pm$0.00} & 6.01{\scriptsize$\pm$0.02} & 10.11{\scriptsize$\pm$0.02} & 15.60{\scriptsize$\pm$0.02} \\
QGap & \textbf{2.96}{\scriptsize$\pm$0.01} & \textbf{5.62}{\scriptsize$\pm$0.02} & \textbf{9.67}{\scriptsize$\pm$0.02} & \textbf{15.22}{\scriptsize$\pm$0.03} & \textbf{2.99}{\scriptsize$\pm$0.01} & \textbf{5.70}{\scriptsize$\pm$0.01} & \textbf{9.81}{\scriptsize$\pm$0.03} & \textbf{15.41}{\scriptsize$\pm$0.01} \\
\midrule
\multicolumn{9}{@{}l}{\emph{paired differences (points), cleaned training labels}} \\
QGap $-$ AnchorFace (tuned) & $-0.25$ & $-0.30$ & $-0.29$ & $-0.17$ & $-0.25$ & $-0.31$ & $-0.29$ & $-0.18$ \\
 & {\scriptsize$[-0.26,-0.23]$} & {\scriptsize$[-0.32,-0.27]$} & {\scriptsize$[-0.32,-0.26]$} & {\scriptsize$[-0.27,-0.09]$} & {\scriptsize$[-0.26,-0.23]$} & {\scriptsize$[-0.33,-0.29]$} & {\scriptsize$[-0.33,-0.26]$} & {\scriptsize$[-0.34,-0.09]$} \\
QGap $-$ Naive & $-0.23$ & $-0.55$ & $-0.98$ & $-1.34$ & $-0.22$ & $-0.57$ & $-0.99$ & $-1.26$ \\
 & {\scriptsize$[-0.25,-0.22]$} & {\scriptsize$[-0.57,-0.53]$} & {\scriptsize$[-1.02,-0.95]$} & {\scriptsize$[-1.46,-1.24]$} & {\scriptsize$[-0.23,-0.20]$} & {\scriptsize$[-0.59,-0.55]$} & {\scriptsize$[-1.03,-0.95]$} & {\scriptsize$[-1.36,-1.15]$} \\
\bottomrule
\end{tabular}
}
\end{table*}

\ifcompact\else\begin{table*}[t]
\centering\footnotesize
\setlength{\tabcolsep}{6pt}
\caption{Paired differences in FNMR (points) on the main test set in mixed
training with $200{,}000$ single-photo identities, with $95\%$
identity-bootstrap intervals. Negative means the first condition is better.
Rows with three seeds compare runs of the same seed. Original training labels.}
\label{tab:contrast}
\adjustbox{max width=\textwidth}{\begin{tabular}{@{}lcccc@{}}
\toprule
contrast & seed & \fmr{5} & \fmr{6} & \fmr{7} \\
\midrule
Naive $-$ MS-only & 2048 & $-0.32$\,{\scriptsize$[-0.35,-0.28]$} & $-0.51$\,{\scriptsize$[-0.56,-0.46]$} & $-0.95$\,{\scriptsize$[-1.10,-0.79]$} \\
\midrule
QGap $-$ Naive & 2048 & $-0.54$\,{\scriptsize$[-0.56,-0.51]$} & $-0.94$\,{\scriptsize$[-0.98,-0.90]$} & $-1.19$\,{\scriptsize$[-1.30,-1.07]$} \\
 & 1 & $-0.54$\,{\scriptsize$[-0.57,-0.52]$} & $-0.96$\,{\scriptsize$[-1.01,-0.93]$} & $-1.19$\,{\scriptsize$[-1.31,-1.08]$} \\
 & 2 & $-0.53$\,{\scriptsize$[-0.55,-0.50]$} & $-0.96$\,{\scriptsize$[-1.00,-0.92]$} & $-1.23$\,{\scriptsize$[-1.34,-1.12]$} \\
\midrule
QGap $-$ AnchorFace (tuned) & 2048 & $-0.30$\,{\scriptsize$[-0.32,-0.27]$} & $-0.28$\,{\scriptsize$[-0.31,-0.25]$} & $-0.04$\,{\scriptsize$[-0.11,+0.03]$} \\
 & 1 & $-0.29$\,{\scriptsize$[-0.31,-0.27]$} & $-0.26$\,{\scriptsize$[-0.29,-0.23]$} & $-0.00$\,{\scriptsize$[-0.07,+0.07]$} \\
 & 2 & $-0.28$\,{\scriptsize$[-0.30,-0.26]$} & $-0.27$\,{\scriptsize$[-0.30,-0.24]$} & $-0.04$\,{\scriptsize$[-0.11,+0.04]$} \\
\midrule
QGap $-$ QGap-1L (tuned) & 2048 & $+0.04$\,{\scriptsize$[+0.02,+0.05]$} & $-0.07$\,{\scriptsize$[-0.09,-0.05]$} & $-0.24$\,{\scriptsize$[-0.30,-0.18]$} \\
 & 1 & $+0.04$\,{\scriptsize$[+0.03,+0.05]$} & $-0.05$\,{\scriptsize$[-0.07,-0.03]$} & $-0.22$\,{\scriptsize$[-0.28,-0.16]$} \\
 & 2 & $+0.06$\,{\scriptsize$[+0.05,+0.08]$} & $-0.06$\,{\scriptsize$[-0.08,-0.04]$} & $-0.25$\,{\scriptsize$[-0.30,-0.18]$} \\
\midrule
AnchorFace (tuned) $-$ Naive & 2048 & $-0.24$\,{\scriptsize$[-0.26,-0.22]$} & $-0.66$\,{\scriptsize$[-0.69,-0.62]$} & $-1.15$\,{\scriptsize$[-1.25,-1.06]$} \\
QGap-1L (tuned) $-$ Naive & 2048 & $-0.57$\,{\scriptsize$[-0.60,-0.55]$} & $-0.87$\,{\scriptsize$[-0.90,-0.83]$} & $-0.95$\,{\scriptsize$[-1.05,-0.85]$} \\
QGap-1L (default) $-$ QGap-Centre & 2048 & $-0.18$\,{\scriptsize$[-0.20,-0.16]$} & $-0.14$\,{\scriptsize$[-0.17,-0.11]$} & $-0.19$\,{\scriptsize$[-0.33,-0.09]$} \\
QGap-1L (default) $-$ AnchorFace (default) & 2048 & $-0.22$\,{\scriptsize$[-0.24,-0.20]$} & $-0.32$\,{\scriptsize$[-0.34,-0.29]$} & $-0.32$\,{\scriptsize$[-0.39,-0.26]$} \\
\bottomrule
\end{tabular}
}
\end{table*}
\fi

\ifcompact\else\begin{figure}[t]
\centering
\includegraphics[width=\figwidth]{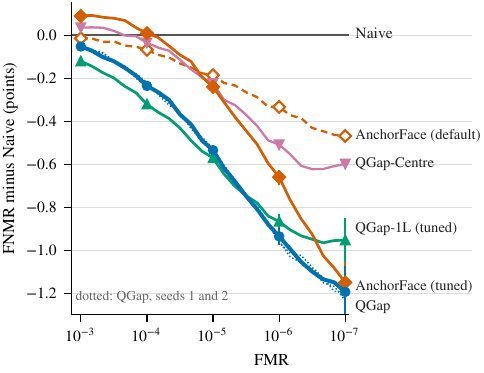}
\caption{FNMR relative to Naive on the main test set, as a function of FMR
($200{,}000$ single-photo identities, seed $2048$). Below zero is better than
Naive. Markers are the tenfold operating points; vertical bars are $95\%$
identity-bootstrap intervals at $10^{-5}$, $10^{-6}$ and $10^{-7}$ for the three
tuned methods. Original training labels.}
\label{fig:delta}
\end{figure}
\fi

\textbf{Naive helps in mixed training.} \cref{tab:cleanmain} reports
mixed-training results with $200{,}000$ single-photo identities for Naive,
AnchorFace (tuned) and QGap, each with three seeds, on the main test set and on
the fresh pool. The first observation is that when single-photo identities are added to MS1MV3 (rather than
used in isolation), the classification loss does benefit from them.
Specifically, Naive improves on Base at $\mathrm{FMR}=10^{-6}$, from $11.10\%$
to $10.65\%$ FNMR, although not at $10^{-4}$, and it is $0.51$ points better
than MS-only at $10^{-6}$. Extending MS-only to the same number of steps does
not improve performance, indicating that the gain is not
explained by additional optimisation time. We therefore treat Naive as the
primary baseline that QGap must surpass.

\textbf{QGap further improves performance.} QGap achieves lower FNMR than Naive
at every operating point in \cref{tab:cleanmain}. At $\mathrm{FMR}=10^{-6}$, the
mean FNMR over three seeds decreases from $10.65\%$ to $9.67\%$; the paired
difference is $0.98$ points with a confidence interval excluding zero. The
improvement increases from $0.55$ points at $10^{-5}$ to $1.34$ points at
$10^{-7}$, and the fresh pool agrees with the main test set within $0.08$
points. Thus, QGap provides an additional gain that exceeds the benefit
obtained from including single-photo identities alone.

\textbf{QGap outperforms a tuned AnchorFace.} AnchorFace (tuned) is the closest
published objective, with its settings selected on the same validation
identities. QGap outperforms it at all four operating points on both identity
sets. From $\mathrm{FMR}=10^{-4}$ to $10^{-7}$ the paired improvements are
$0.25$, $0.30$, $0.29$ and $0.17$ points on the main test set and $0.25$,
$0.31$, $0.29$ and $0.18$ points on the fresh pool, with intervals excluding
zero.

\ifjournal
\textbf{IJB-C and IJB-B.} Because the single-photo identities and the main test identities share a common source, some of the improvement may reflect source-specific adaptation. The IJB benchmarks do not share this source; they are scored with the original labels and one seed. On both IJB-C and IJB-B, QGap attains the lowest FNMR at $\mathrm{FMR}=10^{-4}$. At $10^{-5}$ QGap improves on Naive on IJB-C but is $0.02$ points behind AnchorFace (tuned), about four genuine pairs, and on IJB-B it is behind both Naive and AnchorFace (tuned), by $0.45$ points against the latter. Overall, the gain over Naive transfers to the IJB benchmarks at $10^{-4}$, while these sets are too small to reliably rank methods at lower false match rates (supplement).
\else
\textbf{IJB-C and IJB-B.} Because the single-photo identities and the main test
identities share a common source, some of the improvement may reflect
source-specific adaptation. The IJB benchmarks do not share this source, and
they test whether the ranking on the main test set carries over. At
$\mathrm{FMR}=10^{-4}$ it does: QGap has the lowest FNMR on both benchmarks.
At $10^{-5}$, the deepest operating point at which both benchmarks still have
dozens of impostor pairs behind the threshold, the picture differs from the main
test set. On IJB-C, QGap improves on Naive from $4.39\%$ to $4.28\%$ but is
$0.02$ points behind AnchorFace (tuned), which amounts to about four genuine
pairs. On IJB-B, QGap ($6.96\%$) is behind both Naive ($6.91\%$) and
AnchorFace (tuned) ($6.51\%$), and the gap of $0.45$ points to AnchorFace is
larger than the advantage of QGap on the main test set at the same FMR. The
comparison of default settings behaves alike: on IJB-B at $10^{-5}$,
QGap-1L (default) reaches $7.20\%$ against $6.85\%$ for AnchorFace (default).
The IJB-C columns of the other settings agree (\cref{tab:count,tab:arch}). At
$10^{-5}$, QGap improves on Naive in all ten settings, by $0.08$ to $0.30$
points, whereas against AnchorFace (tuned) it is ahead in four, level in one
and behind in five, with every difference within $0.12$ points.

These results allow two conclusions and leave one question open. The gain over
Naive carries over to a second source at $10^{-4}$, and on IJB-C also at
$10^{-5}$. The advantage over AnchorFace (tuned) at $10^{-5}$ does not appear on
either benchmark. The open question is whether this is because the IJB sets
are small or because the advantage holds only for test identities from the
source of the training identities. With thresholds that rest on $156$ and $80$
impostor pairs from $3{,}531$ and $1{,}845$ subjects, one seed and no
intervals, these benchmarks cannot decide between the two readings, and at
$10^{-6}$ we do not use IJB-C to rank methods.

\fi
\section{Conclusion}
\label{sec:conclusion}

In this paper, we study how identities with a single photograph can be used to train face recognition models for a low false match rate. Two findings about the data came first: fine-tuning a pretrained model on single photographs alone with a margin softmax loss increases FNMR, whereas adding the same kind of identities to a multi-image set of other identities decreases FNMR at low FMR, as long as each single-photo identity is a class with an imprinted centre and augmented positives. A further finding concerns the objective: a margin softmax applies its pressure at the FMR level set by the number of classes, and not at an FMR level that the user specifies.

QGap responds with a loss that names its FMR levels. It pairs each training batch with a queue of recent embeddings, computes the means of the highest impostor scores at two FMR levels, and widens the gap between the first of these two means and the mean of the lowest genuine cosines. In mixed training with $200{,}000$ single-photo identities, it decreases FNMR at $\mathrm{FMR}=10^{-6}$ by $0.98$ percentage points beyond naive training. In comparison to a tuned AnchorFace, which shares the queue of recent embeddings, and with duplicate training labels merged, QGap is better from $\mathrm{FMR}=10^{-4}$ to $10^{-7}$ over three seeds and on two held-out sets of identities, by $0.29$ points at $10^{-6}$ and $0.17$ points at $10^{-7}$. In nine further settings it is better from $10^{-4}$ to $10^{-6}$ with ResNet backbones, and neither method is consistently better at $10^{-7}$. A corpus of single photographs can therefore be put to use over a chosen range of operating points with a loss that is stated in units of FMR.

\ifjournal
The method has two practical strengths. Its settings are given in units of FMR, although they are fractions of the training pairs and still need selection, and it needs no second photograph of a person, so it can be applied to any corpus of single photographs that can be mixed with a multi-image set of other identities. Its weaknesses are these: the gains over a tuned AnchorFace are a few tenths of a point, they are shown for fine-tuned ResNets on one source, and the advantage at $\mathrm{FMR}=10^{-7}$ does not extend to every setting. 
\fi
\ifcompact\else
The method has two practical strengths. Its levels are stated as fractions of the impostor pairs of a training step, which makes them readable as FMRs, although they are not test FMRs and still need selection; and it needs no second photograph of a person, so it can be applied to any corpus of single photographs that can be mixed with a multi-image set of other identities. Its weaknesses are those of \cref{sec:limitations}. Several directions for future work follow from them. First, the comparison on other architecture families should be repeated with models pretrained by one common recipe, to separate the architecture from the pretraining. Second, the hyper-parameters should be selected again for training from scratch, the setting for which UniFace was also designed. Third, a variant found after seeing the test results made a deeper level useful with $200{,}000$ single-photo identities by leaving the highest training pairs out of the loss, and its trim and level should next be selected on validation identities. Fourth, the loss of accuracy with $900{,}000$ single-photo identities points to the balance between real and augmented variation, which a sampling schedule could control; registries with millions of people depend on resolving it. Fifth, the label cleaning of \cref{sec:clean} should be repeated with a rule chosen before any test, since the comparison at the deepest operating point changes when duplicate labels are merged. Finally, the advantage over AnchorFace should be tested on a second source with many subjects, since the IJB benchmarks are too small to confirm or reject it at $10^{-5}$.
\fi
  \ifcompact\ifjournal
\fi\else
\fi
  \ifjournal\nocite{yang2022twoway,grother2026frte1n,holm1979simple,an2021glint360k}\fi
{
  \small
  \bibliographystyle{ieeenat_fullname}
  \bibliography{refs_p2,refs_p2_extra,refs_new}
}
\end{document}